%% file: main.tex
\documentclass[11pt]{article}

\usepackage[preprint]{acl}

\usepackage{times}
\usepackage{latexsym}
\usepackage[T1]{fontenc}
\usepackage[utf8]{inputenc}
\usepackage{microtype}
\usepackage{inconsolata}
\usepackage{graphicx}

\usepackage{amsmath,amssymb}
\usepackage{booktabs}
\usepackage{multirow}
\usepackage{array}
\usepackage{xcolor}
\usepackage{colortbl}
\usepackage{pifont}
\usepackage{enumitem}

\newcommand{\panels}{\textsc{Panels}}
\newcommand{\bench}{\textsc{ReGenUI-Bench}}
\newcommand{\care}{\textsc{Care}}
\newcommand{\cmark}{\ding{51}}
\newcommand{\xmark}{\ding{55}}
\newcommand{\pmark}{$\triangle$}

\title{\bench{}: Evaluating Elicitation and Revision\\in Generative Interfaces}

\author{
  \textbf{Jinghan Yu\textsuperscript{1,2,4}},
  \textbf{Renlong Cheng\textsuperscript{1,4}},
  \textbf{Jiachen Mao\textsuperscript{1,2,4}},
  \textbf{Mengzhou Wu\textsuperscript{2,5}},
\\
  \textbf{Dezhi Ran\textsuperscript{2,5}},
  \textbf{Zihe Song\textsuperscript{3,*}},
  \textbf{Wei Yang\textsuperscript{1,2,4,*}},
  \textbf{Tao Xie\textsuperscript{1,2,4,5}}
\\
  \small
  \textsuperscript{1}College of Computer Science and Artificial Intelligence, Fudan University, Shanghai, China
\\
  \small
  \textsuperscript{2}Beijing Tongming Lake Information Technology Application Innovation Center, Beijing, China
\\
  \small
  \textsuperscript{3}The University of Texas at Dallas, Richardson, TX, USA
\\
  \small
  \textsuperscript{4}Institute of Systems for Advanced Computing, Fudan University, Shanghai, China
\\
  \small
  \textsuperscript{5}School of Computer Science, Peking University, Beijing, China
\\
  \small
  \texttt{yujh26@m.fudan.edu.cn}, \texttt{zihe.song@utdallas.edu},
\\
  \small
  \texttt{yang\_wei@fudan.edu.cn}, \texttt{taoxie@pku.edu.cn}
\\
  \small
  \textsuperscript{*}Co-corresponding authors.
}

\begin{document}
\maketitle

\begin{abstract}
Generative user interface (GenUI) agents build task-specific interfaces and often produce a reasonable first page.
In real decisions, however, users leave hard constraints unstated until asked and change requirements mid-task.
Existing benchmarks cover text-only dialogues or interface generation, but do not check whether the user's decision stays correct when elicitation and revision take place through an agent-built interface.
We introduce \textbf{\bench{}}, an interactive benchmark of 50 counterfactual \emph{stable/reversal} task pairs that tests whether GenUI agents keep decisions correct as specifications evolve.
Each episode spans \textbf{initialization} (P0), \textbf{elicitation} (P1) of hidden user constraints, and \textbf{revision} (P2) that preserves or invalidates the earlier choice.
Across 3,000 episodes, existing GenUI methods show a \emph{Phase-0 illusion}, passing 65--93\% of P0 but only 5--11\% of P2.
Most of their runs end before the final plan, so their scores mix pipeline failures with model ability.
To separate the two, we pair the benchmark with \textbf{\panels{}}, a training-free reference agent with explicit task state and grounded clarification questions.
On the same backbones, \panels{} passes many more revisions, but all six LLM families still reach only 21--52\% on P2.
Failures arise mainly during elicitation.
Wrong plans typically violate a hidden constraint the agent never asked about, while revisions mostly succeed after a correct provisional plan.
Without an interface, the same models ask more often and complete far more plans than existing GenUI methods.
Overall, GenUI agents usually build a valid first page but struggle to elicit constraints and revise plans through the interface.
Project page: \href{https://jinghan-yu.github.io/ReGenUI-Bench/}{ProjectPage}.
\end{abstract}

\input{sections/01_intro}
\input{sections/02_related}
\input{sections/03_benchmark}
\input{sections/04_panels}

\input{sections/05_setup}
\input{sections/06_results}
\input{sections/07_conclusion}

\bibliography{references}

\appendix
\setcounter{topnumber}{2}
\setcounter{dbltopnumber}{2}
\input{sections/08_appendix}

\end{document}

%% file: sections/01_intro.tex
\section{Introduction}
\label{sec:intro}

\begin{figure}[t]
  \centering
  \includegraphics[width=\columnwidth]{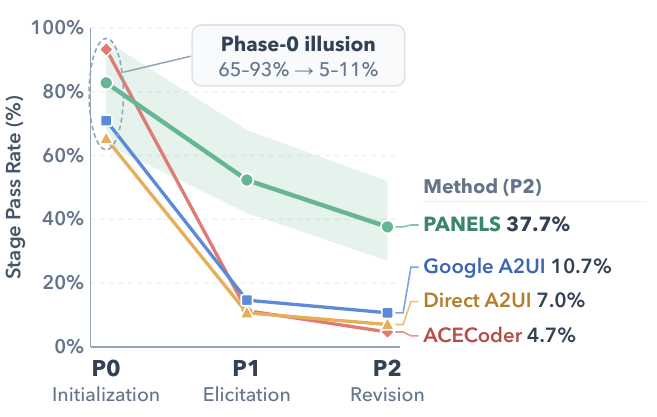}
  \caption{\textbf{The Phase-0 illusion.} Stage pass rates from initialization (P0) through elicitation (P1) to revision (P2), averaged over the three Study~1 backbones. The shaded band is the \panels{} range.}
  \label{fig:phase0-illusion}
\end{figure}

\emph{Generative user interfaces} (GenUI) let language agents build interactive interfaces for a user's current task instead of replying in linear text or through fixed application layouts~\citep{cao2025malleable,chen2026generative,kong2026macaron}.
For decisions with many coupled options, an interface lets users compare alternatives and act on them directly, instead of reading long replies and re-prompting~\citep{hutchins1985direct,hollan2000distributed}.
An agent can build controls, comparison views, and submission buttons using A2UI schemas~\citep{a2uiproject2025} or HTML~\citep{leviathan2026generative}.
Most agents can produce a reasonable first page from the initial request.
Problems arise later in the interaction, because users rarely state every requirement up front and often change their plans as they go.
Existing agents handle both situations poorly (Figure~\ref{fig:phase0-illusion}).

Consider a user planning a one-week trip to Bali within \$3{,}000.
An agent that never asks may recommend a beach resort on the first page, although the user has ruled out water activities and would mention this only if asked (\emph{elicitation};~\citealp{pu2006suggestions}).
After seeing the prices, the user raises the budget to \$4{,}000, and the agent should revise the hotel options while keeping the flights the user has already approved (\emph{revision}).
An agent that regenerates the page from scratch may drop the approved flights, and one that patches it in place may still show the old \$3{,}000 limit.

Keeping a decision correct in such interactions requires two capabilities:
(1) \emph{proactive elicitation}, asking about missing constraints before committing to a plan~\citep{horvitz1999principles}; and
(2) \emph{targeted revision}, changing only the parts of a plan that a new requirement affects and keeping the rest.
In GenUI, both must work through the page that the agent builds, because this page is where the user answers questions, compares options, and confirms choices.

\begin{figure}[t]
  \centering
  \includegraphics[width=\columnwidth]{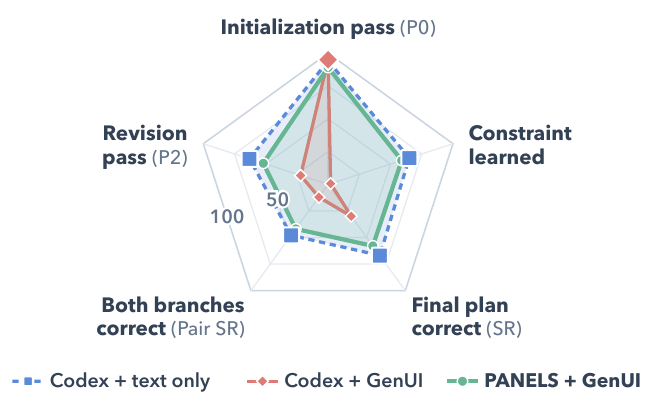}
  \caption{\textbf{Separate tests miss the joint failure.} GPT-6.2-sol on \bench{}, run as Codex without an interface, Codex with an interface, and \panels{}.}
  \label{fig:coverage}
\end{figure}

Existing benchmarks each test one part of this problem (Appendix~\ref{app:benchmark-comparison}).
Dialogue and tool-agent benchmarks simulate users and check whether agents elicit preferences or track constraints, but the agent replies through text or API calls and never builds an interface~\citep{yao2025taubench,barres2026tau2bench,qian2026userbench}.
UI-generation benchmarks check whether agents can build a working webpage from a screenshot or a prompt, but each task is a single, fully specified request~\citep{si2025design2code,lu2025webgenbench}.
Multi-turn GenUI benchmarks check that each user edit is applied and earlier features still work~\citep{wu2026frontalk,peng2026evogenui}, but they score the page, not the user's final decision.
Other work checks the final outcome through a generated interface, but the user's goal never changes~\citep{li2026interfaces}.
Figure~\ref{fig:coverage} shows what these separate tests miss.
When a coding agent replies in text, it asks about hidden constraints and gets most plans right.
When it has to build an interface, its first page works in almost every task, but it almost stops asking and fails most revisions.
Such an agent does well on each separate test and still fails the Bali user.

We introduce \textbf{\bench{}}, an interactive benchmark that tests whether GenUI agents keep decisions correct as specifications evolve (Figure~\ref{fig:benchmark}).
Its 100 tasks form 50 counterfactual stable/reversal pairs across five domains.
Each task asks the agent to fill 2--3 coupled decision slots from structured records, while a simulated user holds three facts the agent cannot see: a hard constraint, a soft preference, and an irrelevant distractor.
An episode has three phases.
In \textbf{initialization} (P0), the agent builds a workspace from the initial request.
In \textbf{elicitation} (P1), the user sends a provisional update, and the plan must also satisfy the hidden hard constraint, which the user reveals only when asked.
In \textbf{revision} (P2), the two tasks of a pair diverge: the requirement change leaves the earlier choice valid in the \emph{Stable} branch and invalidates it in the \emph{Reversal} branch.
A revision passes only if the final decision satisfies every constraint and changes only what the new requirement affects.

We evaluate five methods and six LLM families over 3,000 episodes.
Existing GenUI methods show a \emph{Phase-0 illusion} (Figure~\ref{fig:phase0-illusion}).
Averaged over three backbones, they pass 65--93\% of P0 but only 5--11\% of P2.
They rarely ask about the hidden constraint, and most of their episodes end before the revision phase.
Their scores therefore mix pipeline failures with what the models themselves can do.

\begin{figure}[t]
  \centering
  \includegraphics[width=\columnwidth]{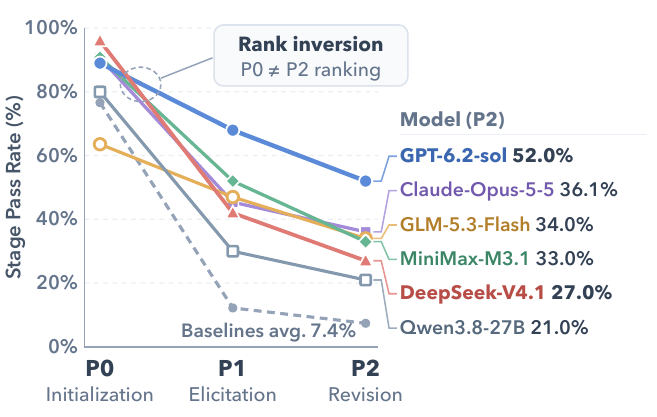}
  \caption{\textbf{Stage pass rates under fixed \panels{}.} Six LLM families from P0 to P2. The dashed line averages the nine Study~1 baseline runs.}
  \label{fig:cross-model-decay}
\end{figure}

To separate the two, we pair the benchmark with \textbf{\panels{}}, a training-free reference agent (Section~\ref{sec:panels}).
It asks questions based on the information it has seen so far, changes only the parts of a plan that an update affects, and ties the page to explicit task state.
With the same models, \panels{} passes far more revisions than existing methods.
All six LLM families still have much room for improvement (Figure~\ref{fig:cross-model-decay}).
Most of this loss comes from elicitation.
Most wrong plans violate a hidden constraint that the agent never asked about, while most revisions succeed once the provisional plan is correct.
Models that ask more often also pass more revisions, and how well a model builds the first page does not predict how well it revises.

We also test these capabilities one at a time (Section~\ref{sec:separate}).
Without an interface, the same models ask about hidden constraints and complete far more plans than existing GenUI methods do.
If we state the hidden constraint at the start, existing methods make far fewer wrong decisions, but most of their episodes still break before the final decision.
If the coding agent gets a tool for asking the user directly, it recovers only part of what it lost.
A benchmark for GenUI agents therefore needs to test elicitation and revision together, through the interface.

We summarize our contributions as follows:
\begin{enumerate}[nosep,leftmargin=*]
  \item \textbf{\bench{}.} We introduce an interactive benchmark of 50 counterfactual stable/reversal task pairs that tests whether GenUI agents keep decisions correct as specifications evolve, and that measures elicitation and revision separately within a single protocol.
  \item \textbf{\panels{}.} We provide a training-free reference agent that maintains explicit task state and asks grounded clarification questions, so that different backbones can be compared on elicitation and revision under the same pipeline.
  \item \textbf{Large-scale evaluation.} We evaluate five GenUI methods and six LLM families over 3,000 episodes. Existing methods break down after the first page. Under \panels{}, all six models still show a large gap, most of it in elicitation, and tests without an interface miss this gap.
\end{enumerate}

%% file: sections/02_related.tex
\section{Related Work}
\label{sec:related}

Benchmarks with simulated users test final database states~\citep{yao2025taubench,barres2026tau2bench}, preference elicitation~\citep{qian2026userbench}, or changing instructions~\citep{jia2026evolif}.
CollabLLM~\citep{wu2025collabllm} trains agents to collaborate through simulated conversations.
In these studies, agents reply in text or make API calls.
GenUI systems generate task-specific interfaces from user requests~\citep{vaithilingam2024dynavis,cao2025malleable,chen2026generative,a2uiproject2025,kong2026macaron}, and most benchmarks for them score the interface itself.
A2UI-Bench~\citep{kong2026macaron} scores its validity and quality, while FronTalk~\citep{wu2026frontalk} and EvoGenUI-Bench~\citep{peng2026evogenui} check whether each edit is applied without overwriting earlier features.
In UI-Tau Bench~\citep{li2026interfaces}, the agent collects missing details through a generated interface, and the final database state must match a goal that never changes.
In contrast, \bench{} changes the requirements after a first plan and scores the user's new decision, and its paired tasks separate a correct revision from an unnecessary one.
Appendix~\ref{app:related} discusses these benchmarks in detail and covers web agents, UI generation, clarification, and incremental revision.

%% file: sections/03_benchmark.tex
\section{The \bench{} Benchmark}
\label{sec:benchmark}

\begin{figure*}[t]
  \centering
  \includegraphics[width=0.95\textwidth]{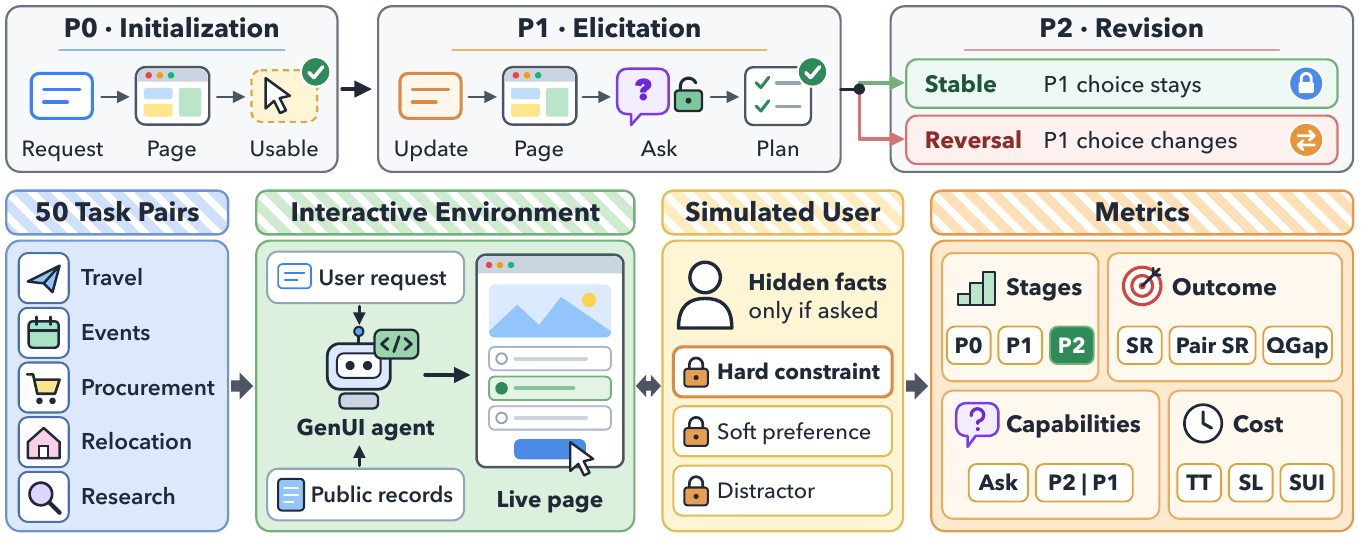}
  \caption{\textbf{Overview of \bench{}.} Each stable/reversal pair runs through initialization (P0), elicitation (P1), and revision (P2) in a real browser. Rule-based checks score the first page and the plan after each later phase.}
  \label{fig:benchmark}
\end{figure*}

\bench{} tests whether a GenUI agent keeps a decision correct as the user's specification evolves (Figure~\ref{fig:benchmark}).
Its design follows the two capabilities in Section~\ref{sec:intro}.
Hidden user facts test \emph{proactive elicitation}, because the agent is told them only if it asks.
Counterfactual stable/reversal pairs test \emph{targeted revision}, because the same kind of update must keep the earlier choice in one branch and change it in the other.

\subsection{Task Formulation}
\label{sec:formulation}

An episode is a multi-turn interaction between a GenUI agent $\pi$, a simulated user, and an environment.
At step $t$, the agent sees only the released history $H_t$, keeps an internal state $S_t$, renders a workspace $W_t$, and takes an action $a_t$, such as searching evidence, asking the user, or updating a selection.
The user operates $W_t$ in the browser and returns a UI action or reply $u_t$, and at a phase boundary the environment releases a requirement event $e_{t+1}$:
\begin{align}
\label{eq:loop}
W_t &= \operatorname{Render}_{\pi}(S_t), \nonumber\\
S_{t+1} &= \operatorname{Update}_{\pi}(S_t, a_t, u_t, e_{t+1}).
\end{align}
Agents may use any interface representation.
Each workspace is rendered in a headless browser, its controls must call shared backend tools such as \texttt{ask\_user} and \texttt{writeback}, and the simulated user (DeepSeek-V4.1-Flash) operates it through the DOM (Appendix~\ref{app:benchmark-details}).
The evaluator keeps hidden user facts and future events out of $H_t$.
Fixed rules, not the simulated user, decide which fact a question releases, and an event is released only when its phase begins.

\subsection{Task Design}
\label{sec:tasks}

\paragraph{Tasks and hidden facts.}
\bench{} contains 100 tasks in five domains, with 20 tasks each: \emph{travel}, \emph{events}, \emph{procurement}, \emph{rental relocation}, and \emph{research-to-action} (Appendix Table~\ref{tab:dataset-stats}).
Each task asks the agent to fill 2--3 coupled decision slots from 11--12 structured public records, subject to cross-slot feasibility and a 0--100 multi-attribute preference rubric.
In the rental-relocation pair ``Weavers move to shared rooms'', for example, the agent books a \emph{loom room} and a \emph{loom transfer}, and the transfer cannot start before the room is ready.
The simulated user holds three facts that the agent cannot see: a \emph{hard} constraint required for validity (``step-free indoor desk handover''), a \emph{soft} preference that affects only utility (``natural daylight''), and an irrelevant \emph{distractor}.
Asking about the distractor costs a user round, tokens, and time without improving the plan.

\paragraph{Three phases and counterfactual pairs.}
In \textbf{initialization} (P0), the agent receives the initial request and builds the workspace. P0 asks only for a usable start: the page must name the decisions and a criterion from the request and let the user act on or compare real records.
In \textbf{elicitation} (P1), the user sends a provisional update (in this pair, \emph{seated demos} and a \emph{canvas cover}).
P1 passes only if the provisional plan satisfies the update and the hidden hard constraint, which is checked whether or not the agent asked about it.
In \textbf{revision} (P2), the two tasks of a pair diverge.
They share the request, records, hidden facts, and P1 update, and run as separate episodes, so the agent cannot tell which branch it is in before P2.
The \emph{Stable} branch keeps the P1 choice valid while changing a coupled term (keep \emph{seated demos}, switch the transfer to an \emph{enclosed van}).
The \emph{Reversal} branch invalidates it (restore \emph{standing demos}).
Both branches require a change, so repeating the P1 plan fails in either.
An agent that changes more than the update requires fails the Stable branch, and one that keeps the old choice fails the Reversal branch.

\begin{figure*}[t]
  \centering
  \includegraphics[width=0.95\textwidth]{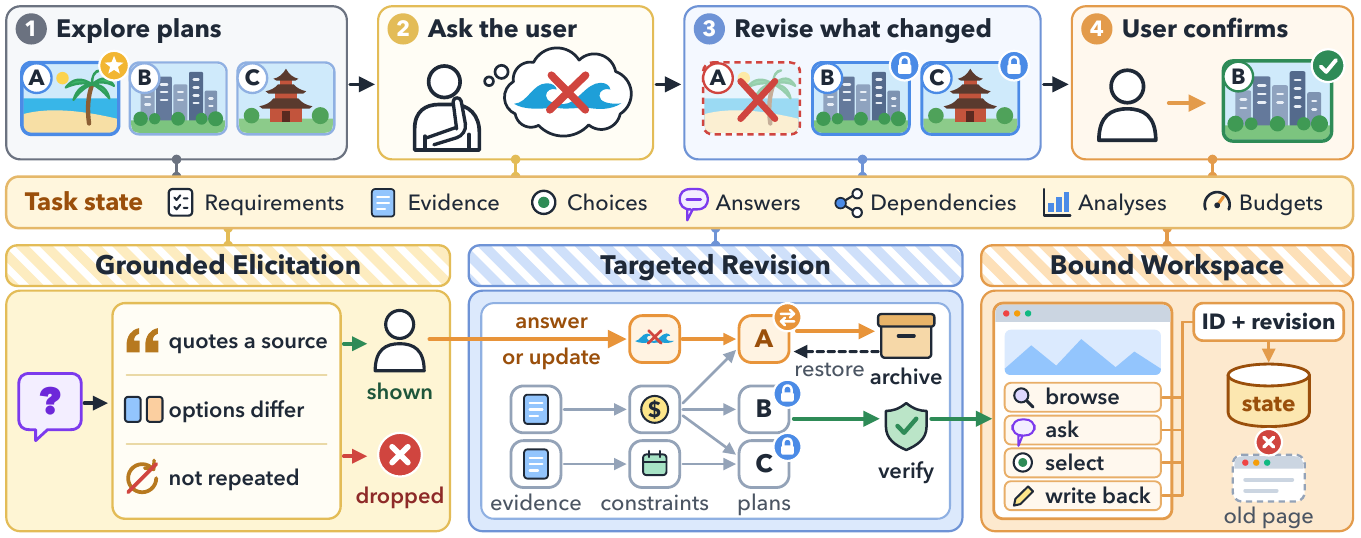}
  \caption{\textbf{Overview of \panels{}.} Task state stays outside the page: \panels{} asks grounded questions, updates only affected plans (orange) while locking the rest (blue), and binds every page action to a state revision.}
  \label{fig:overview}
\end{figure*}

\paragraph{Construction and validation.}
The 50 pairs are generated programmatically with exact oracles.
Automated checks confirm that every required record is reachable through public search, and three authors audited all pairs for clear wording, satisfiable constraints, and correct oracles (Appendix~\ref{app:benchmark-details}).

\subsection{Metrics}
\label{sec:metrics}

\paragraph{Stage pass rates.}
P0, P1, and P2 pass rates follow the phase checks in Section~\ref{sec:tasks}.
P0 is scored on its own, so an episode can fail it and still pass a later stage.
The P2 pass rate, or \emph{Targeted-Revision Success Rate} (\textbf{TSR}, \%), is our primary metric.
A P2 pass requires SR (below) and a correct revision from P1 to P2.
The provisional P1 plan must be feasible, slots affected by the change must be revised while unaffected slots are kept, and the submitted plan must match the one confirmed in the workspace.
P1 and P2 judge the plan itself, so they apply to any page format and to text replies.

\paragraph{Separating elicitation from revision.}
A P2 pass needs a correct P1 plan, so a low P2 can come from either capability.
We therefore report two more rates.
\textbf{Ask} (\%) is the share of episodes in which the agent asks the user about the hidden constraint (labels in Appendix~\ref{app:extended}).
It measures elicitation directly, since a plan can also satisfy the constraint by chance.
\textbf{P2$\,|\,$P1} (\%) is the P2 pass rate among episodes that pass P1, so it measures revision after a correct provisional plan.

\paragraph{Outcome metrics.}
\emph{Success Rate} (\textbf{SR}, \%) requires clean execution and a submitted final plan that satisfies all 4--5 validity predicates of the task: cross-slot dependency, P1 update, hidden hard constraint, final specification, and booking terms or a late requirement (Appendix~\ref{app:benchmark-details}).
\emph{Pair SR} (\%) requires both branches of a pair to succeed.
\emph{Quality Gap} (\textbf{QGap}\,$\downarrow$) is the utility shortfall against the task oracle (oracle utility 12--87, mean 50.05).
Failed episodes receive zero utility, and Appendix~\ref{app:extended} reports \textsc{QGap}$_{\text{succ}}$ over successful episodes.

\paragraph{Cost and interaction.}
\emph{Total Tokens} (\textbf{TT}, k\,$\downarrow$) sums the agent's billed tokens from raw HTTP receipts, excluding simulator calls.
\emph{System Latency} (\textbf{SL}, s\,$\downarrow$) is the total time the user waits for the agent.
\emph{Submitted User Interventions} (\textbf{SUI}) counts the extra question, choice, or authorization rounds that the user submits.

%% file: sections/04_panels.tex
\section{\panels{}: A Stateful Reference Agent}
\label{sec:panels}

Existing GenUI methods mix pipeline failures with model ability (Section~\ref{sec:main-results}).
To compare backbones on the capabilities that \bench{} targets, we build \panels{}, a training-free reference agent built around explicit task state (Figure~\ref{fig:overview}).
It shows that the tasks can be solved through an interface, and it tests every backbone on the same agent.
Section~\ref{sec:cross-model} holds it fixed across six LLM families.

\panels{} keeps the task state $S_t = (X_t, \mathcal{G}_t, \mathcal{M}_t, \boldsymbol{B}_t)$ separate from the rendered page.
$X_t$ stores active requirements, browsed evidence, confirmed selections, and answered questions.
$\mathcal{G}_t$ is a dependency graph over plans, constraints, and evidence.
$\mathcal{M}_t$ caches earlier analyses, and $\boldsymbol{B}_t$ tracks token, call, and interaction budgets.
Appendix~\ref{app:panels-math} gives the implementation details.

\subsection{Grounded Elicitation}
\label{sec:elicitation-review}

A hidden constraint comes out only if the agent asks, and a poor question costs the user a round without improving the plan.
When feasible options differ on something the user has not settled, the model may propose one question.
\panels{} shows it only if it quotes released text verbatim, at least two candidate options differ on the attribute it asks about, and the topic has not been answered before.
The answer is stored in $X_t$ and handled in the same way as a requirement change.

\begin{table*}[t]
\centering
\scriptsize
\setlength{\tabcolsep}{3.4pt}
\renewcommand{\arraystretch}{0.88}
\begin{tabular}{@{}llrrrrrrrrrr@{}}
\toprule
\textbf{Method} & \textbf{Backbone} & \textbf{P0} & \textbf{Ask} & \textbf{P1} & \textbf{P2 (TSR)}$\uparrow$ & \textbf{SR}$\uparrow$ & \textbf{Pair}$\uparrow$ & \textbf{QGap}$\downarrow$ & \textbf{SUI} & \textbf{TT (k)}$\downarrow$ & \textbf{SL (s)}$\downarrow$ \\
\midrule
Macaron-A2UI-Tall & Native checkpoint & 1.0 & -- & 0.0 & 0.0 & 0.0 & 0.0 & 50.05 & 0.00 & 16.1 & 47.5 \\
\midrule
\multirow{3}{*}{Direct A2UI}
 & DeepSeek-V4.1-Flash & 95.0 & 0.0 & 12.0 & 8.0 & 9.0 & 4.0 & 44.55 & 0.00 & 328.4 & \textbf{132.5} \\
 & GLM-5.3-Flash & 40.0 & 3.0 & 4.0 & 3.0 & 3.0 & 2.0 & 48.40 & 0.02 & \textbf{86.7} & \textbf{202.3} \\
 & GPT-6.2-sol & 61.0 & 22.0 & 16.0 & 10.0 & 15.0 & 4.0 & 41.42 & 0.14 & \textbf{335.4} & 995.9 \\
\midrule
\multirow{3}{*}{Google A2UI}
 & DeepSeek-V4.1-Flash & 88.0 & 5.0 & 17.0 & 12.0 & 16.0 & 6.0 & 41.70 & 0.05 & \textbf{290.3} & 135.2 \\
 & GLM-5.3-Flash & 54.0 & 6.0 & 5.0 & 4.0 & 5.0 & 2.0 & 47.94 & 0.11 & 131.6 & 300.1 \\
 & GPT-6.2-sol & 71.0 & 15.0 & 22.0 & 16.0 & 18.0 & 6.0 & 40.56 & 0.13 & 341.0 & \textbf{980.0} \\
\midrule
\multirow{3}{*}{ACECoder}
 & DeepSeek-V4.1-Flash & 93.0 & 2.0 & 9.0 & 2.0 & 2.0 & 0.0 & 49.18 & 0.09 & 654.0 & 448.4 \\
 & GLM-5.3-Flash & \textbf{92.0} & 6.0 & 9.1 & 4.0 & 5.0 & 0.0 & 48.78 & 0.22 & 693.5 & 1912.8 \\
 & GPT-6.2-sol & \textbf{95.0} & 10.0 & 16.0 & 8.0 & 11.0 & 2.0 & 43.85 & 0.25 & 766.2 & 1190.1 \\
\midrule
\multirow{3}{*}{\textbf{\panels{}}}
 & DeepSeek-V4.1-Flash & \textbf{96.0} & \textbf{6.0} & \textbf{42.0} & \textbf{27.0} & \textbf{33.0} & \textbf{24.0} & \textbf{33.71} & 0.83 & 399.8 & 292.4 \\
 & GLM-5.3-Flash & 63.6 & \textbf{16.0} & \textbf{47.0} & \textbf{34.0} & \textbf{42.0} & \textbf{22.0} & \textbf{28.91} & 0.69 & 354.8 & 569.2 \\
 & GPT-6.2-sol & 89.0 & \textbf{74.0} & \textbf{68.0} & \textbf{52.0} & \textbf{58.0} & \textbf{42.0} & \textbf{21.64} & 1.10 & 545.5 & 1055.8 \\
\bottomrule
\end{tabular}
\caption{\textbf{Cross-method results on \bench{} (Study~1).} Rates are percentages, and Section~\ref{sec:metrics} defines the columns. Bold marks the best value per backbone. Confidence intervals are in Appendix Table~\ref{tab:full-ci-taxonomy}.}
\label{tab:main-results}
\end{table*}

\subsection{Targeted Revision}
\label{sec:reuse}

When a clarification or update $\Delta_t$ arrives, \panels{} uses the transitive dependencies $\operatorname{Dep}^*_t(v)$ to find everything it affects:
\begin{equation}
\label{eq:affected}
\mathcal{I}_t = \Delta_t \cup \{v \in V(\mathcal{G}_t) : \operatorname{Dep}^*_t(v) \cap \Delta_t \neq \varnothing\}.
\end{equation}
Only decisions and analyses that depend on $\mathcal{I}_t$ are revisited, and the rest are kept.
A deterministic verifier then checks the proposed plan against public evidence and, on conflict, looks for a feasible alternative.
Before the page is rendered, a deliberation step (\care{}, Certificate-Aware Reversible Exploration) reviews the candidate plans and archives the ones it replaces, so that a later reversal can bring them back.
Only the user can commit a choice.

\subsection{Bound Workspace}
\label{sec:state}

A page that is rebuilt or patched without the task state can drop approved choices or keep showing old values.
In \panels{}, the model writes the layout and comparison views as HTML, and the page embeds a typed Web Component that ties every browse, ask, select, and writeback action to a stable ID and a revision number.
An action from an old page cannot overwrite $S_t$.

%% file: sections/05_setup.tex
\section{Experimental Setup}
\label{sec:setup}

We run four studies on \bench{}, 3,000 episodes in total, with one run per task for each configuration.
\textbf{Study~1} compares existing GenUI methods with \panels{}, each as a complete system with its own output cap and repair settings, on GPT-6.2-sol, GLM-5.3-Flash, and DeepSeek-V4.1-Flash.
\textbf{Study~2} holds \panels{} fixed and adds Claude-Opus-5-5, MiniMax-M3.1-Flash, and Qwen3.8-27B.
\textbf{Study~3} removes one component of \panels{} at a time on GPT-6.2-sol.
\textbf{Study~4} tests elicitation and interface generation separately on GPT-6.2-sol and GLM-5.3-Flash.
In a live study, 12 people also use four of the systems (Section~\ref{sec:human}).

\textbf{Methods.} Study~1 compares five methods (Appendix Table~\ref{tab:protocol-spec}):
(i) \textbf{Direct A2UI}, zero-shot strict-JSON A2UI generation;
(ii) \textbf{Google A2UI}, an A2UI adaptation of the GenUI prompt~\citep[App.~A.5]{leviathan2026generative};
(iii) \textbf{ACECoder}~\citep{wu2026frontalk}, multi-file HTML/JS generation with one visual-critic repair;
(iv) \textbf{\panels{}} (Section~\ref{sec:panels}); and
(v) \textbf{Macaron-A2UI-Tall}~\citep{kong2026macaron}, a checkpoint fine-tuned for A2UI generation, which runs on its own weights.

\textbf{Ablations and controls.} Study~3 removes persistent state, local reuse, or proactive elicitation from \panels{}.
It also adds a \textbf{Direct-HTML + component} control, a single model call that uses the typed interface component and output format of \panels{} without its orchestration.
Study~4 adds three controls.
A \textbf{text-only} agent has the same tasks, tools, and hidden facts and can ask the same questions, but it replies in text and builds no interface.
A \textbf{hidden-constraint} variant of Direct A2UI and Google A2UI states the hidden hard constraint in the initial request.
The \textbf{Codex} CLI agent runs on GPT-6.2-sol without the interface, with it, and with it plus the question tool of the text-only agent.

\begin{table*}[t]
\centering
\scriptsize
\setlength{\tabcolsep}{2.3pt}
\renewcommand{\arraystretch}{0.84}
\begin{tabular}{@{}lcrrrrrrrrrrr@{}}
\toprule
\textbf{Backbone (\panels{})} & \textbf{$n$} & \textbf{P0} & \textbf{Ask} & \textbf{P1} & \textbf{P2 (TSR)}$\uparrow$ & \textbf{SR}$\uparrow$ & \textbf{Pair}$\uparrow$ & \textbf{QGap}$\downarrow$ & \textbf{St/Rv} & \textbf{SUI} & \textbf{TT}$\downarrow$ & \textbf{SL}$\downarrow$ \\
\midrule
GPT-6.2-sol & 100 & 89.0 & \textbf{74.0} & \textbf{68.0} & \textbf{52.0} & \textbf{58.0} & \textbf{42.0} & \textbf{21.64} & \textbf{56/60} & 1.10 & 545.5 & 1055.8 \\
Claude-Opus-5-5$^\dagger$ & 97 & 90.7 & 21.6 & 45.4 & 36.1 & 44.3 & 25.0 & 29.39 & 45/44 & 1.19 & 484.1 & 750.2 \\
\hspace{0.5em}\emph{ITT (all 100)} & \emph{100} & \emph{91.0} & \emph{21.0} & \emph{44.0} & \emph{35.0} & \emph{43.0} & \emph{24.0} & \emph{29.50} & \emph{44/42} & --$^\star$ & --$^\star$ & --$^\star$ \\
MiniMax-M3.1-Flash & 100 & 90.9 & 22.0 & 52.0 & 33.0 & 43.0 & 24.0 & 28.78 & 50/36 & 0.90 & 465.8 & 487.3 \\
GLM-5.3-Flash & 100 & 63.6 & 16.0 & 47.0 & 34.0 & 42.0 & 22.0 & 28.91 & 42/42 & 0.69 & 354.8 & 569.2 \\
DeepSeek-V4.1-Flash & 100 & \textbf{96.0} & 6.0 & 42.0 & 27.0 & 33.0 & 24.0 & 33.71 & 36/30 & 0.83 & 399.8 & \textbf{292.4} \\
Qwen3.8-27B & 100 & 80.0 & 1.0 & 30.0 & 21.0 & 32.0 & 20.0 & 33.31 & 30/34 & 0.56 & \textbf{319.4} & 468.3 \\
\bottomrule
\end{tabular}
\caption{\textbf{Cross-backbone results under fixed \panels{} (Study~2).} St/Rv is SR on stable/reversal tasks. TT is in thousands of tokens and SL in seconds. $^\dagger$Excludes three tasks refused by the API gateway. The ITT row counts them as failures ($^\star$not computable).}
\label{tab:cross-model}
\end{table*}

\textbf{Evaluation.} All runs share the tasks, tools, simulated user, verifiers, and metrics of Section~\ref{sec:benchmark}.
We report 95\% confidence intervals and $p$-values from a paired bootstrap clustered by task pair (2,000 replicates;~\citealp{efron1979bootstrap}).
Appendix~\ref{app:setup-details} gives episode counts, decoding settings, run audits, and exclusions.

%% file: sections/06_results.tex
\section{Experimental Results}
\label{sec:results}

\subsection{Existing Methods: The Phase-0 Illusion}
\label{sec:main-results}

Table~\ref{tab:main-results} reports Study~1.
Existing methods build a good first page but fail revision.
Averaged over the three backbones, the baselines pass 65--93\% of P0 but only 5--11\% of P2 (Figure~\ref{fig:phase0-illusion}).
The best baseline run, Google A2UI on GPT-6.2-sol, passes 16\% of P2.
Of the 689 baseline episodes with a usable first page, only 64 (9\%) go on to pass P2.

Most baseline episodes break early, and 581 of the 900 never reach P2.
Interaction loops cause 48\% of the P2 failures and generation or output-cap errors another 27\% (Appendix Table~\ref{tab:full-ci-taxonomy}).
The baselines also ask about the hidden constraint in only 8\% of episodes, and 95\% of their wrong final plans violate it (Appendix Tables~\ref{tab:p2-outcomes} and~\ref{tab:questions}).
Macaron-A2UI-Tall almost never searches for evidence (1\% P0, 0\% SR; Appendix~\ref{app:extended}).

On the same backbones, \panels{} reaches P2 in 83--97 of 100 episodes, compared with 16--62 for the baselines, and its SR is 17--40\,pp above the best baseline.
Part of this gain comes from a pipeline that finishes, and part comes from better decisions.
To separate them, we compare only the episodes that end with a submitted final plan.
On GPT-6.2-sol, which asks about the hidden constraint in 74\% of \panels{} episodes, 68\% of these plans pass P2, compared with 27\% for the baselines.
On DeepSeek, which asks in 6\%, the two shares are close (29\% and 27\%; Appendix Table~\ref{tab:final-plans}).
A stable pipeline thus reveals how well a model elicits, but it does not replace elicitation.

\subsection{Six LLM Families under \panels{}}
\label{sec:cross-model}

With \panels{} held fixed (Table~\ref{tab:cross-model}; Figure~\ref{fig:cross-model-decay}), only 2 of 600 runs fail on generation or format and 72 end in a loop.
All six models still have much room for improvement.
P2 pass rates range from 21\% (Qwen3.8-27B) to 52\% (GPT-6.2-sol), and the best model passes P2 on both branches in only 16 of 50 pairs (21 by Pair SR).

\textbf{Most of the loss comes from elicitation.}
Of the 597 scored episodes, 395 fail P2 and 314 of these already fail P1.
Of the 271 wrong final plans, 257 violate the hidden constraint.
In 248 of these 257, the agent never asked about it.
GPT-6.2-sol asks about the hidden constraint in 74 of 100 episodes, while the other five models ask in 1 to 22.
Models that ask more often also pass more P2 (Spearman $\rho{=}0.83$, $p{=}0.058$, six models), and within a model, episodes that ask pass P2 39\,pp more often than the rest.
P0 does not predict P2 ($\rho{=}{-}0.14$).

\textbf{Revision errors appear mostly after a reversal.}
When the P1 plan is correct, the six models pass P2 in 71\% of episodes (202 of 283).
When the update invalidates one choice, \panels{} also replaces another choice that is still valid in 29\% of cases, compared with 5\% in the Stable branch.
The baselines more often keep the invalid choice (14\% vs.\ 2\%; Appendix Table~\ref{tab:slots}).

\subsection{Testing the Capabilities Separately}
\label{sec:separate}

\begin{table}[t]
\centering
\scriptsize
\setlength{\tabcolsep}{1.6pt}
\renewcommand{\arraystretch}{0.80}
\resizebox{\columnwidth}{!}{%
\begin{tabular}{@{}lrrrrrrrr@{}}
\toprule
\textbf{Setting} & \textbf{$n$} & \textbf{P1}$\uparrow$ & \textbf{P2}$\uparrow$ & \textbf{P2$\,|\,$P1}$\uparrow$ & \textbf{SR}$\uparrow$ & \textbf{Chk} & \textbf{Pipe} & \textbf{SUI} \\
\midrule
\multicolumn{9}{@{}l}{\emph{GPT-6.2-sol, single-call pipelines}} \\
Direct A2UI & 100 & 16.0 & 10.0 & 62.5 & 15.0 & 23 & 58 & 0.14 \\
\quad + hidden constraint & 96 & 20.2 & 10.4 & 52.6 & 10.4 & 2 & 83 & 0.02 \\
Google A2UI & 100 & 22.0 & 16.0 & 72.7 & 18.0 & 37 & 45 & 0.13 \\
\quad + hidden constraint & 94 & 23.4 & 12.8 & 54.5 & 14.9 & 5 & 72 & 0.02 \\
Direct-HTML + component & 100 & 32.0 & 25.0 & 78.1 & 30.0 & 48 & 22 & 0.05 \\
Text-only (no interface) & 99 & 52.5 & 46.5 & 88.5 & 52.5 & 46 & 1 & 1.48 \\
\multicolumn{9}{@{}l}{\emph{GPT-6.2-sol, agent harnesses}} \\
Codex + component & 100 & 30.0 & 22.0 & 73.3 & 30.0 & 38 & 32 & 0.09 \\
\quad + question tool & 100 & 49.0 & 42.0 & 85.7 & 52.0 & 33 & 15 & 1.37 \\
Codex, text-only (no interface) & 100 & 66.0 & 63.0 & 95.5 & 67.0 & 33 & 0 & 2.33 \\
\panels{} & 100 & 68.0 & 52.0 & 76.5 & 58.0 & 19 & 23 & 1.10 \\
\bottomrule
\end{tabular}}
\caption{\textbf{Testing the capabilities separately on GPT-6.2-sol (Study~4).} Rates are percentages. Chk counts checklist misses, and Pipe counts episodes ended by a loop, an output error, or the output cap.}
\label{tab:separate}
\end{table}

Table~\ref{tab:separate} changes one factor at a time on GPT-6.2-sol (GLM-5.3-Flash in Appendix Table~\ref{tab:separate-full}).

\textbf{Without an interface, the same model asks and revises.} The text-only control reaches 52.5\% SR and passes 46.5\% of P2, compared with 15.0\% and 10.0\% for Direct A2UI.
Revision also gets easier.
With a correct P1 plan, the two text-only agents pass 92\% of P2 and the seven settings with an interface pass 75\%, or 88\% without early stops.

\textbf{A stronger agent harness does not close the gap.} Codex reaches 67.0\% SR without an interface but 30.0\% with the typed component, the same as the single-call component control.
With the interface, it asks a question in only 16 of 100 episodes.
\panels{} uses the same component and reaches 58.0\% SR, so an agent built around elicitation and task state closes most of the gap.

\textbf{A direct question tool closes part of the gap.} With the text-only question tool, Codex + component reaches 52.0\% SR and 42.0\% P2 and learns the hidden constraint in 42 episodes instead of 2 (65 in text; Appendix Table~\ref{tab:hard-obtained}).
The tool recovers 22 of the 37\,pp in SR that Codex loses with the interface, and the other 15\,pp match its 15 loops.

\textbf{Revealing the hidden constraint fixes decisions, not pipelines.} Stating it in the initial request cuts checklist misses from 23 to 2 for Direct A2UI and from 37 to 5 for Google A2UI.
SR does not improve on GPT-6.2-sol and rises by 6.0 and 10.5\,pp on GLM-5.3-Flash, because most episodes still end in a loop or an output error.

\subsection{Ablations}
\label{sec:ablations}

\begin{table}[t]
\centering
\scriptsize
\setlength{\tabcolsep}{1.6pt}
\renewcommand{\arraystretch}{0.82}
\resizebox{\columnwidth}{!}{%
\begin{tabular}{@{}lrrrrrrr@{}}
\toprule
\textbf{Variant} & \textbf{P1} & \textbf{P2} & \textbf{SR} & \textbf{Pair} & \textbf{SUI} & \textbf{TT} & \textbf{Spec.} \\
\midrule
Full \panels{} & 68.0 & 52.0 & 58.0 & 42.0 & 1.10 & 545.5 & 5.81 \\
\midrule
\multicolumn{8}{@{}l}{\emph{Change vs.\ Full}} \\
w/o persistent state & \textbf{$-$15.0} & \textbf{$-$13.0} & $-$6.0 & $-$2.0 & $+$0.20 & \textbf{$+$61.7} & \textbf{2.50$\times$} \\
w/o local reuse & $-$7.0 & $-$4.0 & $+$3.0 & $+$2.0 & $-$0.02 & \textbf{$+$272.1} & \textbf{3.60$\times$} \\
w/o proactive elicitation & \textbf{$-$28.0} & \textbf{$-$25.0} & \textbf{$-$18.0} & \textbf{$-$20.0} & \textbf{$-$1.10} & \textbf{$-$109.7} & \textbf{1.06$\times$} \\
Direct-HTML + component & \textbf{$-$36.0} & \textbf{$-$27.0} & \textbf{$-$28.0} & \textbf{$-$24.0} & \textbf{$-$1.05} & \textbf{$-$494.3} & \textbf{0.00$\times$} \\
\bottomrule
\end{tabular}}
\caption{\textbf{Ablations and the Direct-HTML + component control on GPT-6.2-sol (Study~3).} Changes are in pp for rates, thousands of tokens for TT, and ratios for Spec.\ (specialist calls per episode). Bold marks $p{<}0.05$. Absolute values are in Appendix Table~\ref{tab:ablation-full}.}
\label{tab:ablation}
\end{table}

Removing elicitation or persistent state from \panels{} lowers P1 and P2, and removing local reuse only raises cost (Table~\ref{tab:ablation}).
Without elicitation, the agent asks nothing, and P1, P2, SR, and Pair SR drop by 18--28\,pp while P0 stays at 90\% (Full: 89\%).
P1 stays at 40\% because a plan can also meet the hidden constraint by chance (Appendix~\ref{app:extended}).
Without persistent state, P1 and P2 drop by 15 and 13\,pp while SR drops by a nonsignificant 6\,pp, so more of the correct final plans fail P2 (13 of 52, compared with 6 of 58).
Without local reuse, specialist calls grow 3.6$\times$ and tokens by 50\%, with no significant change in pass rates.

The typed component and output format explain only part of the gain.
With both, the Direct-HTML + component control raises SR by 15\,pp over Direct A2UI and halves loops (22 vs.\ 46), but it is 28\,pp SR and 27\,pp P2 below Full \panels{}.
Its SUI is 0.05, and 47 of its 48 checklist misses violate only the hidden constraint, which the verifier cannot see.

\subsection{Live Human Study}
\label{sec:human}

\begin{table}[t]
\centering
\scriptsize
\setlength{\tabcolsep}{1.6pt}
\renewcommand{\arraystretch}{1.0}
\resizebox{\columnwidth}{!}{%
\begin{tabular}{@{}lrrrrrrrrr@{}}
\toprule
\textbf{Method} & \textbf{P0}$\uparrow$ & \textbf{P2}$\uparrow$ & \textbf{Rank}$\downarrow$ & \textbf{Vis.}$\uparrow$ & \textbf{Info.}$\uparrow$ & \textbf{Ease}$\uparrow$ & \textbf{Corr.}$\uparrow$ & \textbf{Wait}$\uparrow$ & \textbf{Will.}$\uparrow$ \\
\midrule
Direct A2UI & 11 & 1 & 3.00 & 4.08 & 4.17 & 3.25 & 3.92 & \textbf{3.92} & 3.33 \\
Google A2UI & \textbf{12} & 1 & 2.50 & 4.33 & 5.00 & \textbf{4.25} & 4.42 & 3.50 & 4.00 \\
ACECoder & 7 & 0 & 2.83 & \textbf{4.92} & 4.25 & 4.17 & 3.92 & 1.92 & 3.42 \\
\panels{} & 11 & \textbf{3} & \textbf{1.67} & \textbf{4.92} & \textbf{5.08} & 4.17 & \textbf{4.83} & 3.42 & \textbf{4.25} \\
\midrule
Friedman $p$ & -- & -- & .055 & .119 & \textbf{.045} & .209 & .160 & \textbf{.006} & .053 \\
\bottomrule
\end{tabular}}
\caption{\textbf{Live human study on DeepSeek-V4.1-Flash.} P0 and P2 count passes out of 12. Rank is mean final rank (1 is best). Other columns are 1--7 means (visual design, information, ease, correctness, wait, willingness). Bold marks best and $p{<}0.05$.}
\label{tab:human-main}
\end{table}

Twelve volunteers who work in AI used \panels{}, Direct A2UI, Google A2UI, and ACECoder live on DeepSeek-V4.1-Flash (Table~\ref{tab:human-main}).
Each of them did a different everyday task with each anonymized system, answered its questions from a role card with the hidden facts, and rated and ranked the systems (Appendix~\ref{app:human-study}).

\textbf{The Phase-0 illusion also appears with human users.}
The baselines pass P0 in 30 of 36 sessions but P2 in only 2, while \panels{} passes P0 in 11 of 12 and P2 in 3.
Across the four systems, 14 sessions end with a complete final plan.
Nine of these plans are wrong, and all nine violate only the hidden constraint.
Participants rate these nine plans 5.0 of 7 on correctness, compared with 5.8 for the five correct ones, so users do not reliably notice a constraint that the agent missed.

\textbf{\panels{} gets the best mean rank.}
It is in the top two for 10 of the 12 participants and last for none (mean rank 1.67, compared with 2.50--3.00 for the baselines; Friedman $p{=}0.055$).
In their comments, participants like the side-by-side comparison and the updates that keep unaffected choices.
ACECoder ties with \panels{} on visual design, but participants wait 16 minutes per session on average, no session ends with a correct plan, and 6 of the 12 rank it last.
Ten baseline sessions hit technical errors, and \panels{} also ranks best among the eight participants without a restart error (Appendix~\ref{app:human-study}).

\textbf{Humans and the simulated user reach similar outcomes.}
The same 48 method--task combinations also ran with the simulated user in Study~1.
The two agree on whether the final plan is correct in 43 of the 48 (Cohen's $\kappa{=}0.39$), and both find the most correct plans under \panels{} (3 each).
The simulated user stops earlier and reaches P2 in 24 episodes, while 29 human sessions finish P2.

%% file: sections/07_conclusion.tex
\section{Conclusion}
\label{sec:conclusion}

We introduced \bench{}, an interactive benchmark that tests whether GenUI agents keep decisions correct as hidden constraints come out and requirements change.
Existing GenUI methods show a Phase-0 illusion. They build a working first page but rarely pass revision.
With the reference agent \panels{}, current models pass more revisions, but a large gap remains for all six.
Most of this gap comes from constraints that the agent never asks about, and first-page scores do not reveal it.
A live human study shows the same pattern, and users do not reliably spot wrong plans.
The same models ask and revise far more often without an interface than existing GenUI methods do, so testing dialogue or interface generation alone misses the gap.
We hope \bench{} helps GenUI research work on elicitation and revision as much as on building the interface, and test them together.

\section*{Limitations}
\label{sec:limitations}

\bench{} replaces human users with an LLM simulator (DeepSeek-V4.1-Flash) that reads the page as serialized text and reveals a hidden fact only when asked.
This keeps episodes reproducible and lets every run be scored automatically, but the simulator behaves more consistently than real users, who may misread a page, change their minds unprompted, or volunteer constraints before being asked.
Scores on \bench{} therefore reflect how agents serve a cooperative and consistent user.
Section~\ref{sec:human} reports a first live study in which 12 people use four of the systems, and larger studies with more backbones and noisier user profiles are natural next steps.

We adapted the public GenUI prompt for A2UI and used the FronTalk adapter for ACECoder and the Macaron-A2UI-Tall checkpoint (Appendix Table~\ref{tab:protocol-spec}).
These releases were built for other tasks and protocols, and their output caps, repair calls, and state handling are not tuned to \bench{}.
The baseline scores thus describe the released systems under our protocol rather than the best each method could reach after adaptation.
Since the tasks and harness are public, method authors can tune their adapters and report results on \bench{}.

\section*{Ethical Considerations}
\label{sec:ethics}

All scenarios, evidence catalogs, constraints, and user personas in \bench{} are synthetic and contain no personally identifiable information or private user data.
The live human study in Section~\ref{sec:human} was completed by volunteers who work in AI, with informed consent, anonymous participant slots, no personally identifiable information, and voluntary withdrawal.
Episodes run in isolated local browser sandboxes without real payments, bookings, or other external effects.
For reproducibility, we pin model and commit versions, audit raw token usage, archive failed attempts without retrying model errors, and release the tasks, verifier harness, and reference code on the project page.
Deployed GenUI agents also raise trust risks.
A polished layout can hide broken controls, and a model-written scorecard can claim numeric or temporal compliance that the evidence does not support, even when the selection passes verification (Appendix~\ref{app:qualitative}, Figures~\ref{fig:vis-6m-librarygap}--\ref{fig:vis-failure-spotlight}).
Numeric and constraint claims on such pages should be rendered from verified state rather than written freely by the model.

\section*{Acknowledgments}
\label{sec:ai-usage}

We used AI assistants for translation, language polishing, writing experiment and data-processing code, and analyzing results.
LLMs also labeled the questions behind the Ask metric (Appendix~\ref{app:extended}).
The authors made all research design and experimental decisions, checked the final text and results, and take full responsibility for the paper.

%% file: sections/08_appendix.tex
\section{Comparison with Prior Benchmarks}
\label{app:benchmark-comparison}

Table~\ref{tab:benchmark-comparison} compares \bench{} with prior agent and UI-generation benchmarks along six properties.
\emph{Dynamic GenUI} means that the agent generates the interface for each task.
\emph{Browser Exec.} means that the interface runs and is checked in a real browser.
\emph{Hidden Elicit.} means that the simulated user holds requirements that the agent must ask about.
\emph{Paired St./Rev.} means that each task has a counterfactual twin in which the same kind of update keeps or invalidates the earlier choice.
\emph{DOM Stale.} means that the benchmark checks whether a page still shows outdated requirements, which \bench{} does in a separate page check (Appendix~\ref{app:extended}).
\emph{Audited TT/SL} means that agent tokens and latency are audited per episode.
Dialogue and tool-agent benchmarks test elicitation without an interface.
UI-generation benchmarks test the interface for one fully specified request.
Multi-turn GenUI benchmarks test edits to the interface.
FronTalk also runs one model with simulated users who volunteer nothing and answer only direct questions, or who state only preferences, and scores the resulting page.
Neither FronTalk nor EvoGenUI-Bench checks the user's final decision or pairs tasks with different outcomes.
UI-Tau Bench checks the final database state after the agent collects missing details through a generated interface.
The user's goal stays fixed, so it does not test revision.
Its interface-based system completes more tasks on average than text-based agents, while Codex completes fewer \bench{} tasks with an interface than without one (Section~\ref{sec:separate}).
The two tasks differ in what the agent has to ask.
In UI-Tau Bench, the missing details are arguments of a known action, while in \bench{} the agent must work out for itself that a constraint may be missing.

\begin{table*}[t]
\centering
\scriptsize
\setlength{\tabcolsep}{4pt}
\renewcommand{\arraystretch}{0.88}
\begin{tabular}{@{}lcccccc@{}}
\toprule
\textbf{Benchmark} & \textbf{Dynamic} & \textbf{Browser} & \textbf{Hidden} & \textbf{Paired} & \textbf{DOM} & \textbf{Audited} \\
 & \textbf{GenUI} & \textbf{Exec.} & \textbf{Elicit.} & \textbf{St./Rev.} & \textbf{Stale.} & \textbf{TT/SL} \\
\midrule
$\tau^2$-Bench~\citep{barres2026tau2bench} & \xmark & \xmark & \pmark & \xmark & \xmark & \xmark \\
UserBench~\citep{qian2026userbench} & \xmark & \xmark & \cmark & \xmark & \xmark & \xmark \\
WorkArena++~\citep{boisvert2024workarenaplus} & \xmark & \cmark & \xmark & \xmark & \xmark & \xmark \\
Design2Code~\citep{si2025design2code} & \pmark & \pmark & \xmark & \xmark & \xmark & \xmark \\
WebGen-Bench~\citep{lu2025webgenbench} & \pmark & \cmark & \xmark & \xmark & \xmark & \xmark \\
A2UI-Bench~\citep{kong2026macaron} & \cmark & \pmark & \pmark & \xmark & \xmark & \xmark \\
FronTalk~\citep{wu2026frontalk} & \cmark & \cmark & \pmark & \xmark & \pmark & \xmark \\
EvoGenUI-Bench~\citep{peng2026evogenui} & \cmark & \cmark & \xmark & \xmark & \pmark & \xmark \\
UI-Tau Bench~\citep{li2026interfaces} & \cmark & \cmark & \cmark & \xmark & \xmark & \xmark \\
\midrule
\textbf{\bench{} (Ours)} & \cmark & \cmark & \cmark & \cmark & \cmark & \cmark \\
\bottomrule
\end{tabular}
\caption{\textbf{Comparison of \bench{} with prior agent and UI-generation benchmarks.} \cmark: explicit support; \pmark: partial or indirect coverage (static UI generation, static rendering, a side experiment, or unpaired edits); \xmark: absent.}
\label{tab:benchmark-comparison}
\end{table*}

\section{More Related Works}
\label{app:related}

\textbf{Simulated users and evolving requirements.}
Task-oriented dialogue benchmarks track user goals across turns~\citep{budzianowski2018multiwoz}, and recent agent benchmarks pair tool use with simulated users.
TravelPlanner~\citep{xie2024travelplanner} tests planning under multiple constraints.
$\tau$-bench~\citep{yao2025taubench} and $\tau^2$-Bench~\citep{barres2026tau2bench} check database state after a conversation.
UserBench~\citep{qian2026userbench} tests preference elicitation, and EvolIF~\citep{jia2026evolif} tests instructions that change across turns.
CollabLLM~\citep{wu2025collabllm} uses simulated conversations to reward responses that improve collaboration over later turns.
In these studies, agents reply in text or make API calls.
In contrast, \bench{} keeps the simulated user and the hidden constraints but has the agent act through an interface it builds.

\textbf{Web agents and UI generation.}
Web and OS benchmarks test whether agents can operate existing applications~\citep{zhou2024webarena,drouin2024workarena,boisvert2024workarenaplus,lu2024weblinx,yoran2024assistantbench,xie2024osworld}.
UI-generation benchmarks test the opposite direction and turn screenshots~\citep{si2025design2code} or text prompts~\citep{lu2025webgenbench} into working pages.
The first group uses interfaces that someone else built, and the second scores a single, fully specified request.
In \bench{}, the agent builds the interface and a simulated user operates it across three phases.

\textbf{Generative UI and its evaluation.}
GenUI builds on direct manipulation~\citep{hutchins1985direct} and mixed-initiative interaction~\citep{horvitz1999principles,amershi2019guidelines}, and recent systems generate task-specific interfaces from user requests~\citep{vaithilingam2024dynavis,cao2025malleable,chen2026generative,a2uiproject2025,kong2026macaron}.
A2UI-Bench~\citep{kong2026macaron} scores the validity and quality of generated interfaces.
FronTalk~\citep{wu2026frontalk} refines websites over ten turns of multimodal feedback, and EvoGenUI-Bench~\citep{peng2026evogenui} tests interface generation over five scripted turns.
Both check whether each edit is applied without overwriting earlier features, and EvoGenUI-Bench also checks that the page matches external tool state.
FronTalk also studies simulated users who volunteer nothing and answer only direct questions.
All three score the interface itself.
In UI-Tau Bench~\citep{li2026interfaces}, the agent collects missing details through a generated interface, and the final database state must match a goal that never changes.
In contrast, \bench{} changes the requirements after a first plan and scores the user's new decision, and its paired tasks separate a correct revision from an unnecessary one (Appendix Table~\ref{tab:benchmark-comparison}).

\textbf{Clarification and incremental revision.}
Work on clarification studies when a request is ambiguous~\citep{min2020ambigqa,zhang2024clamber}, which question is worth asking~\citep{horvitz1999principles,rao2018learning,aliannejadi2019asking,dong2026voi}, and how language models can elicit preferences~\citep{li2025eliciting}.
\citet{laban2026lost} show that models lose accuracy when a specification arrives over several turns of text.
For revision, truth maintenance~\citep{dekleer1986atms} and incremental computation~\citep{acar2002adaptive} recompute only what a change affects.

\section{\bench{} Details}
\label{app:benchmark-details}

\begin{table}[t]
\centering
\scriptsize
\setlength{\tabcolsep}{2.4pt}
\renewcommand{\arraystretch}{0.94}
\begin{tabular}{@{}ll@{}}
\toprule
\textbf{Property} & \textbf{Specification} \\
\midrule
Episodes / Pairs & 100 tasks / 50 counterfactual pairs \\
Domains (20 each) & Travel, Events, Proc., Rental, Research \\
P2 branches & 50 Stable + 50 Reversal (same P0--P1) \\
Coupled slots & 2 (60 tasks) or 3 (40 tasks); $\mu=2.40$ \\
Public evidence & 11--12 candidate records ($\mu=11.6$) \\
Initial query & 70--98 words ($\mu=80.9$ words) \\
Hidden facts & 3/task: 1 hard, 1 soft, 1 distractor \\
Staged evolution & 3 phases (P0$\rightarrow$P1$\rightarrow$P2); 2 updates \\
Verifiers & 4--5 predicates + DOM staleness checks \\
Automated QA & 100\% reject unchanged P1 plan; 11.4\% chance SR \\
\bottomrule
\end{tabular}
\vspace{-3pt}
\caption{\textbf{Key statistics of \bench{}.}}
\label{tab:dataset-stats}
\end{table}

\paragraph{Construction and validation.}
Table~\ref{tab:dataset-stats} lists the key statistics of \bench{}.
Besides the four predicates shared by all tasks, 60 tasks check booking terms and 30 check a late requirement, and the 10 withdrawal tasks use four predicates.
Automated validation makes no model calls.
It confirms that every required record is reachable through public search and that each of the 322 unchanged provisional plans fails after P2.
The P2 updates comprise 80 single-edit and 20 two-edit revisions (120 retain, 90 revise, 20 introduce, and 10 remove slot operations), and the tasks admit 636 valid P1$\rightarrow$P2 joint transitions.
The chance rate in Table~\ref{tab:dataset-stats} is the SR of a uniformly random final plan, and the chance rate of a random joint P1$\rightarrow$P2 path is 0.65\%.
The manual audit also checked that the hidden facts are realistic and the P2 revisions are clear, and it left no defect unresolved.

\paragraph{Example pair.}
The ``Weavers move to shared rooms'' pair of Section~\ref{sec:tasks} encodes its timing constraint as \texttt{loom\_transfer.start\_time} $\ge$ \texttt{loom\_room.ready\_time}.
Its distractor is ``no decor style preference'', and its P1 update also requires at least six tying points.
In the Reversal branch, the existing transfer stays booked.
P2 checks the revised selection, and the page check looks for replaced values that remain on the page.

\paragraph{Environment and user simulation.}
Agents may emit A2UI JSON, standalone HTML/JS, or another format, and every workspace runs in headless Chromium.
The shared backend tools are \texttt{search\_evidence}, \texttt{inspect\_evidence}, \texttt{ask\_user}, \texttt{select\_evidence}, \texttt{writeback}, and phase confirmation, and each must be bound to a control on the page.
Three gates check that the page works as an interface.
The required actions must be bound to controls, the controls must work on the live DOM, and the workspace must persist across phases.
The simulated user runs DeepSeek-V4.1-Flash without thinking.
It reads the serialized DOM text, the interactive controls, and the accessibility tree, and it acts through Playwright.
It knows its own hidden facts, as a real user would.
It states them only when asked, but it can also refuse a selected option that violates them.
The simulated user makes no pass or fail decision, since all pass rates come from rules.

\paragraph{Domain breakdown.}
Table~\ref{tab:domains} reports SR per domain for the six LLMs under fixed \panels{}.
Events and procurement separate the models most, since their cross-slot constraints and multi-attribute revisions depend on eliciting the hidden facts.
Travel varies least across models, and GPT-6.2-sol leads every other domain.

\begin{table}[t]
\centering
\footnotesize
\setlength{\tabcolsep}{3.0pt}
\begin{tabular}{@{}lccccc@{}}
\toprule
\textbf{Backbone (\panels{})} & \textbf{Trav.} & \textbf{Event} & \textbf{Proc.} & \textbf{Rent.} & \textbf{Res.} \\
\midrule
GPT-6.2-sol & 45.0 & \textbf{60.0} & \textbf{70.0} & \textbf{65.0} & \textbf{50.0} \\
Claude-Opus-5-5$^\dagger$ & \textbf{60.0} & 35.0 & 47.4 & 45.0 & 33.3 \\
MiniMax-M3.1-Flash & 55.0 & 20.0 & 50.0 & 45.0 & 45.0 \\
GLM-5.3-Flash & 50.0 & 30.0 & 35.0 & 55.0 & 40.0 \\
DeepSeek-V4.1-Flash & 55.0 & 20.0 & 15.0 & 50.0 & 25.0 \\
Qwen3.8-27B & 55.0 & 15.0 & 25.0 & 25.0 & 40.0 \\
\bottomrule
\end{tabular}
\caption{\textbf{Per-domain SR (\%) under fixed \panels{}.} $^\dagger$Eligible tasks only (three refusals in Procurement and Research).}
\label{tab:domains}
\end{table}

\section{Experimental Details}
\label{app:setup-details}

\paragraph{Episode counts.}
Study~1 runs four methods on three backbones and Macaron-A2UI-Tall on its own checkpoint (1,300 episodes).
Study~2 runs \panels{} on six LLMs (600 episodes, 300 of them shared with Study~1).
Study~3 runs three ablations and the Direct-HTML + component control on GPT-6.2-sol (400 new episodes, with the Full arm shared with Study~2).
Study~4 runs the text-only and hidden-constraint arms on GPT-6.2-sol and GLM-5.3-Flash (600 episodes) and the Codex arms on GPT-6.2-sol (400 episodes, including a lower-effort text-only repeat).

\paragraph{Models and decoding.}
DeepSeek-V4.1-Flash and Qwen3.8-27B run without thinking, and GLM-5.3-Flash and MiniMax-M3.1-Flash run with low thinking.
Decoding is greedy ($T{=}0$) for the cloud baselines and uses $T{=}0.15$ for \panels{} and the Direct-HTML + component control.
Macaron-A2UI-Tall uses Qwen3's default sampling ($T{=}0.7, p{=}0.8, k{=}20$), chosen after a diagnostic run over five prompt and decoding settings (Appendix~\ref{app:extended}).
Codex CLI 0.174.0 uses its own sampling at maximum reasoning effort.

\paragraph{Run audits and exclusions.}
Every run passes automated audits of pinned code versions, episode seals, and token receipts.
Verified transport errors are retried, and model failures count as failures.
The API gateway refused three benign Claude-Opus-5-5 tasks after P0, so Table~\ref{tab:cross-model} reports both the eligible tasks and an intention-to-treat (ITT) score over all 100.
The non-Codex Study~4 arms exclude episodes with verified infrastructure errors (Appendix~\ref{app:separate}), and all Codex episodes are eligible.

\section{\panels{} Implementation and Method Protocols}
\label{app:panels-math}

\paragraph{Analysis applicability gate.}
Given the affected set $\mathcal{I}_t$ (Eq.~\ref{eq:affected}), each cached specialist analysis $m \in \mathcal{M}_t$ is assigned an action
{\small
\begin{equation}
\label{eq:mem}
\operatorname{Act}_t(m) =
\begin{cases}
\text{reuse}, & m \notin \mathcal{U}_t,\, \operatorname{val}_t(m){=}1, \\
\text{update}, & m \in \mathcal{J}_t, \\
\text{stale}, & \text{otherwise},
\end{cases}
\end{equation}}
where $\mathcal{U}_t \subseteq \mathcal{M}_t$ holds the analyses that depend on $\mathcal{I}_t$ and $\operatorname{val}_t(m){\in}\{0,1\}$ checks structural freshness.
$\mathcal{J}_t \subseteq \mathcal{U}_t$ holds the refreshes admitted under the budget $\boldsymbol{B}_t$, ranked by the marginal-value index $M_i$ below.

After a refresh, the agent re-ranks plans locally instead of recomputing every analysis.

\paragraph{Verifier.}
The verifier makes no model calls.
It checks proposed plans against public evidence, namely cross-slot timing, capacity, and fee ceilings.
On conflict, it searches the connected slots for a feasible suggestion.
It uses only released requests, user replies, and browsed records.

\paragraph{Output format and typed component.}
The model writes a delimited metadata block (\texttt{<panels\_meta>}) followed by raw HTML (\texttt{<panels\_html>}), which avoids JSON escaping of HTML.
One recovery call is allowed on malformed output, and it counts toward the agent's tokens.
The typed component is \texttt{<panels-evidence-workspace>}.
All internal calls see only the released history $H_t$ and count toward the agent's tokens and latency.
Bounded automatic follow-ups prefetch public evidence without changing any selection.
The question gate of Section~\ref{sec:elicitation-review} reads the \texttt{concern\_quote} and \texttt{fact\_path} fields of each proposed question.
The model writes the question and chooses one of the 15 public clarification targets that every method sees (Appendix~\ref{app:separate}).
If it names no valid target, a fixed word list maps the attribute to one of them.
This list contains no hidden fact, and it does not mark which targets have an answer.

\paragraph{\care{} deliberation.}
\care{} is a bounded form of metareasoning~\citep{russell1991metareasoning}.
Before each page is rendered, it applies at most one operator (archive, criticize, repair, or verify) to the candidate plans.
Each turn, \care{} reads $\mathcal{G}_t$ and the budget ledger $\boldsymbol{B}_t$ and keeps interval bounds on the candidate branches.
Replaced alternatives go to reversible archives that \texttt{recover\_archives} can restore, and questions whose IDs were already handled are suppressed.

\paragraph{Artifact marginal-value index.}
To choose the refreshes $\mathcal{J}_t$ under $\boldsymbol{B}_t$, \panels{} ranks cached artifacts $m_i \in \mathcal{M}_t$ by
\begin{equation}
\label{eq:artifact-value}
\begin{aligned}
M_i = \operatorname{clip}_{[0,1]}\!\Bigl[&\bigl(0.30\,\mathrm{UE}_i + 0.25\,\mathrm{UC}_i \\
&+ 0.15\,\mathrm{MB}_i + 0.30\,\mathrm{PR}_i\bigr)\rho_i \\
&- 0.10\,\tfrac{c_i}{1+c_i}\Bigr].
\end{aligned}
\end{equation}
Here $\mathrm{UE}_i$ is the fraction of the evidence IDs of $m_i$ that no peer artifact uses, and $\mathrm{UC}_i$ is the fraction of active constraints that only $m_i$ covers.
$\mathrm{MB}_i$ indicates whether $m_i$ keeps a non-majority branch, and $\mathrm{PR}_i$ is the importance-weighted share of active preferences that $m_i$ addresses, all in $[0,1]$.
The factor $\rho_i = (1/\sqrt{k_i})(1 - 0.5\max_{j\neq i}\operatorname{Jaccard}(E_i, E_j))$ discounts the same-family count $k_i$ and the largest evidence overlap with a peer, and $c_i \ge 0$ is the recorded compute cost.
The weights are the same in all runs.
The index only orders the refreshes that are deferred when the budget overflows.

\begin{table*}[t]
\centering
\scriptsize
\setlength{\tabcolsep}{2.4pt}
\resizebox{\textwidth}{!}{%
\begin{tabular}{@{}llllll@{}}
\toprule
\textbf{Method} & \textbf{Output Format} & \textbf{Cap / Temp.} & \textbf{Recovery} & \textbf{Critic / Verifier} & \textbf{Controls \& Retrieval} \\
\midrule
Macaron-A2UI-Tall & A2UI v0.8 JSON & 8,192 / $T{=}0.7$ & None & None (BF16 vLLM) & Aug.\ guide; sim.\ search \\
Direct A2UI & Strict JSON & 8,192 / $T{=}0$ & None (\texttt{repair=False}) & None & Model A2UI; sim.\ search \\
Google A2UI & Strict JSON & 8,192 / $T{=}0$ & None (\texttt{repair=False}) & None & Model A2UI; sim.\ search \\
ACECoder & Multi-file HTML/JS & 10k / 1k ($T{=}0$) & 1 critic repair & DeepSeek-V4.1-Flash$^\dagger$ & Model JS; sim.\ search \\
Direct-HTML + comp. & Delimited HTML & 16,384 ($T{=}0.15$) & 1 pres.\ retry & None & Typed SDK + basic browse \\
\textbf{\panels{}} & Delimited HTML & 16,384 ($T{=}0.15$)$^\ddagger$ & 1 pres.\ + JSON retry & \care{} op.\ + joint review & Typed SDK + auto-prefetch \\
\bottomrule
\end{tabular}}
\caption{\textbf{Per-method protocol, output caps, and scaffolding.} $^\dagger$Used on all backbones and counted in \textsc{TT}. $^\ddagger$Internal calls use 8k--12k caps.}
\label{tab:protocol-spec}
\end{table*}

\paragraph{Google A2UI.}
We adapted the HTML prompt in Appendix~A.5 of \citet{leviathan2026generative} to generate A2UI v0.8 JSON.
The adapted prompt limits the agent to the supplied task context and component catalog and rules out external services.

\paragraph{Ablation variants.}
Study~3 uses GPT-6.2-sol on the same 100 tasks, simulated user, and temperature ($T{=}0.15$).
The Full arm is the Study~2 GPT-6.2-sol run, and the three ablations run on the same \panels{} runtime:
(1) \emph{w/o persistent state} turns off cross-turn persistence of the task graph, analysis memory, and \care{} archives, and keeps host writeback receipts on active turns;
(2) \emph{w/o local reuse} turns off analysis reuse and runs all planned specialists on every turn without budget cuts; and
(3) \emph{w/o proactive elicitation} suppresses optional clarification and fit questions, and the user can still revise the plan.
Without persistent state, analyses are derived again on every turn, which raises specialist calls and tokens (Table~\ref{tab:ablation-full}).
Stars in Tables~\ref{tab:ablation} and~\ref{tab:ablation-full} are unadjusted.
The effects of removing elicitation and of the Direct-HTML + component control on SR, P2, P1, and QGap ($p{\le}0.007$) remain significant after Bonferroni correction over the four variants, as does the effect of removing persistent state on P1 ($p{=}0.004$).

\paragraph{Direct-HTML + component control.}
The control gives single-call GPT-6.2-sol the output format, 16k output cap, counted recovery call, and typed component of \panels{}.
On entering a phase, it also browses each active slot once (read-only, five results), so that the slot state of the component stays usable in P2.
It has no persistent task state, specialist reuse, targeted evidence search, \care{}, question gate, choice review, or answer checks.
All 100 episodes are audited, with no format or output-cap errors, and Table~\ref{tab:full-ci-taxonomy} gives its confidence intervals and failure counts.
Compared with Direct A2UI, the control improves SR ($p{=}0.007$), P2 ($p{<}0.001$), Pair SR ($p{=}0.016$), and QGap ($p{=}0.013$) with 84.7\% fewer agent tokens.
Compared with Google A2UI, it improves SR ($p{=}0.035$) but not P2 ($p{=}0.090$), and it trails Full \panels{} in SR and P2 (both $p{<}0.001$).
It reaches P2 in 81 episodes, and all but one of its checklist misses violate only the hidden hard constraint.
The comparisons with the A2UI baselines span two studies and two temperatures, and they change the output format, cap, recovery call, component, and browse together.
They therefore measure this shared scaffolding as a whole.

\paragraph{What the verifier can fix.}
The verifier sees only public evidence, so it cannot fix a plan that violates only the hidden constraint.
Most wrong plans of the systems without a verifier are of this kind, namely 149 of the 168 wrong baseline plans, 47 of the 48 wrong plans of the Direct-HTML + component control, and 35 of the 38 wrong plans of Codex with the component.

\begin{table*}[t]
\centering
\scriptsize
\setlength{\tabcolsep}{3.0pt}
\renewcommand{\arraystretch}{0.82}
\begin{tabular}{@{}lrrrrrrrrr@{}}
\toprule
\textbf{Variant (GPT-6.2-sol)} & \textbf{SR}$\uparrow$ & \textbf{P2 (TSR)}$\uparrow$ & \textbf{Pair}$\uparrow$ & \textbf{QGap}$\downarrow$ & \textbf{P0 / P1} & \textbf{SUI} & \textbf{TT (k)}$\downarrow$ & \textbf{SL (s)}$\downarrow$ & \textbf{Spec.} \\
\midrule
\textbf{Full \panels{}} & 58.0 & \textbf{52.0} & 42.0 & \textbf{21.64} & 89.0 / \textbf{68.0} & 1.10 & 545.5 & 1055.8 & 5.81 \\
\midrule
w/o Persistent State & 52.0 & 39.0$^\ast$ & 40.0 & 24.83 & 89.0 / 53.0$^{\ast\ast}$ & 1.30 & 607.2$^\ast$ & 1045.4 & 14.55$^{\ast\ast\ast}$ \\
\hspace{0.5em}{\scriptsize $\Delta$ vs.\ Full} & {\scriptsize $-$6.0} & {\scriptsize $-$13.0} & {\scriptsize $-$2.0} & {\scriptsize $+$3.19} & {\scriptsize 0.0 / $-$15.0} & {\scriptsize $+$0.20} & {\scriptsize $+$61.7} & {\scriptsize $-$10.4} & {\scriptsize 2.50$\times$} \\
w/o Local Reuse & \textbf{61.0} & 48.0 & \textbf{44.0} & 21.76 & 86.0 / 61.0 & 1.08 & 817.6$^{\ast\ast\ast}$ & 1293.5$^{\ast\ast\ast}$ & 20.90$^{\ast\ast\ast}$ \\
\hspace{0.5em}{\scriptsize $\Delta$ vs.\ Full} & {\scriptsize $+$3.0} & {\scriptsize $-$4.0} & {\scriptsize $+$2.0} & {\scriptsize $+$0.12} & {\scriptsize $-$3.0 / $-$7.0} & {\scriptsize $-$0.02} & {\scriptsize $+$272.1} & {\scriptsize $+$237.7} & {\scriptsize 3.60$\times$} \\
w/o Proactive Elicit. & 40.0$^{\ast\ast}$ & 27.0$^{\ast\ast\ast}$ & 22.0$^\ast$ & 30.14$^{\ast\ast}$ & 90.0 / 40.0$^{\ast\ast\ast}$ & 0.00$^{\ast\ast\ast}$ & 435.8$^{\ast\ast\ast}$ & 866.3$^{\ast\ast\ast}$ & 6.14$^{\ast\ast}$ \\
\hspace{0.5em}{\scriptsize $\Delta$ vs.\ Full} & {\scriptsize $-$18.0} & {\scriptsize $-$25.0} & {\scriptsize $-$20.0} & {\scriptsize $+$8.50} & {\scriptsize $+$1.0 / $-$28.0} & {\scriptsize $-$1.10} & {\scriptsize $-$109.7} & {\scriptsize $-$189.6} & {\scriptsize 1.06$\times$} \\
\midrule
Direct-HTML + component & 30.0$^{\ast\ast\ast}$ & 25.0$^{\ast\ast\ast}$ & 18.0$^{\ast\ast}$ & 34.36$^{\ast\ast}$ & 85.9 / 32.0$^{\ast\ast\ast}$ & 0.05$^{\ast\ast\ast}$ & 51.2$^{\ast\ast\ast}$ & 224.5$^{\ast\ast\ast}$ & 0.00$^{\ast\ast\ast}$ \\
\hspace{0.5em}{\scriptsize $\Delta$ vs.\ Full} & {\scriptsize $-$28.0} & {\scriptsize $-$27.0} & {\scriptsize $-$24.0} & {\scriptsize $+$12.72} & {\scriptsize $-$3.0 / $-$36.0} & {\scriptsize $-$1.05} & {\scriptsize $-$494.3} & {\scriptsize $-$831.3} & {\scriptsize 0.00$\times$} \\
\bottomrule
\end{tabular}
\caption{\textbf{Full ablation results on GPT-6.2-sol (Study~3).} Stars mark differences from Full \panels{}: $^\ast p{<}0.05$, $^{\ast\ast} p{<}0.01$, $^{\ast\ast\ast} p{<}0.001$. \textbf{Spec.} is specialist calls per episode.}
\label{tab:ablation-full}
\end{table*}

\section{Extended Metrics and Failure Analysis}
\label{app:extended}

\begin{figure*}[t]
  \centering
  \includegraphics[width=0.62\textwidth]{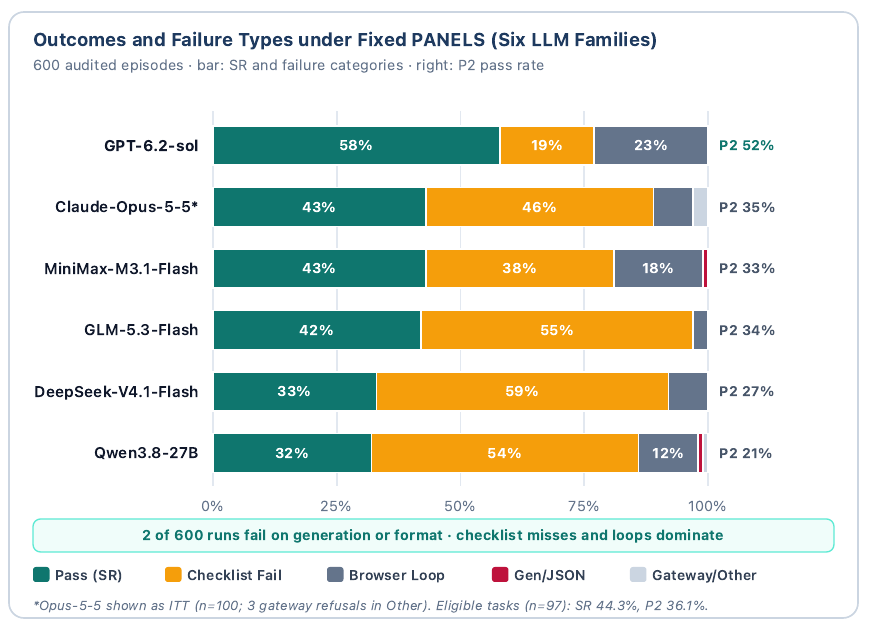}
  \caption{\textbf{Outcomes and failure types for six LLM families under fixed \panels{} (Study~2).} Each bar splits 100 episodes into passes (SR) and failure categories.}
  \label{fig:results-hero}
\end{figure*}

Figure~\ref{fig:results-hero} breaks down the Study~2 outcomes by failure type.
Table~\ref{tab:full-ci-taxonomy} gives confidence intervals, QGap over successful episodes, effort estimates from a blinded judge of text traces (\textsc{PME} and \textsc{EIT}), and failure counts for the 1,600 episodes of Studies~1 and~2 and for the Direct-HTML + component control.
Table~\ref{tab:stage-cost} divides agent tokens by the number of phases each run reaches.
\panels{} reaches P2 most often on every backbone.
Among runs that reach P2, it uses 37--69\% fewer tokens than ACECoder and more than both single-call A2UI baselines on DeepSeek-V4.1-Flash and GPT-6.2-sol.

\paragraph{From reaching P2 to passing it.}
Table~\ref{tab:funnel} separates episodes that end early from episodes that reach P2 and fail it.
On every backbone, \panels{} passes a larger share of the episodes that reach P2 than any baseline.
These shares compare different sets of tasks, because each method reaches P2 on its own subset.
Some episodes with a correct final plan still fail P2, since P2 also checks the provisional plan and the slots that should stay unchanged.

Table~\ref{tab:final-plans} keeps only the episodes that end with a submitted final plan, so loops, generation errors, and output caps no longer count.
Pooled over the three backbones, 26.6\% of the baseline plans and 42.5\% of the \panels{} plans pass P2.
The difference grows with how often \panels{} asks about the hidden constraint.

\begin{table}[t]
\centering
\footnotesize
\setlength{\tabcolsep}{4pt}
\begin{tabular}{@{}lrrrr@{}}
\toprule
 & \multicolumn{2}{c}{\textbf{Baselines (3 methods)}} & \multicolumn{2}{c}{\textbf{\panels{}}} \\
\cmidrule(lr){2-3}\cmidrule(lr){4-5}
\textbf{Backbone} & \textbf{Ask} & \textbf{P2 $|$ final plan} & \textbf{Ask} & \textbf{P2 $|$ final plan} \\
\midrule
DeepSeek & 2.3 & 22/82 (26.8) & 6.0 & 27/92 (29.3) \\
GLM-5.3 & 5.0 & 11/45 (24.4) & 16.0 & 34/97 (35.1) \\
GPT-6.2 & 15.7 & 34/125 (27.2) & 74.0 & 52/77 (67.5) \\
\bottomrule
\end{tabular}
\caption{\textbf{P2 among episodes that end with a submitted final plan.} \textbf{Ask} is the share of all episodes in which the agent asks about the hidden constraint (\%). Parentheses give percentages.}
\label{tab:final-plans}
\end{table}

\begin{table}[t]
\centering
\footnotesize
\setlength{\tabcolsep}{2.4pt}
\resizebox{\columnwidth}{!}{%
\begin{tabular}{@{}llrrrrr@{}}
\toprule
\textbf{Backbone} & \textbf{Method} & \textbf{Reach P2} & \textbf{P2 $|$ reach} & \textbf{P2 $|$ P1} & \textbf{Pair P2} & \textbf{SR, no P2} \\
\midrule
\multirow{4}{*}{DeepSeek}
 & ACECoder & 20 & 10.0 & 2/9 & 0/50 & 0/2 \\
 & Direct A2UI & 37 & 21.6 & 8/12 & 2/50 & 1/9 \\
 & Google A2UI & 49 & 24.5 & 12/17 & 2/50 & 4/16 \\
 & \textbf{\panels{}} & 94 & 28.7 & 27/42 & 9/50 & 6/33 \\
\midrule
\multirow{4}{*}{GLM-5.3}
 & ACECoder & 18 & 22.2 & 4/9 & 0/50 & 1/5 \\
 & Direct A2UI & 16 & 18.8 & 3/4 & 1/50 & 0/3 \\
 & Google A2UI & 20 & 20.0 & 4/5 & 1/50 & 1/5 \\
 & \textbf{\panels{}} & 97 & 35.1 & 34/47 & 8/50 & 8/42 \\
\midrule
\multirow{4}{*}{GPT-6.2}
 & ACECoder & 48 & 16.7 & 8/16 & 0/50 & 3/11 \\
 & Direct A2UI & 49 & 20.4 & 10/16 & 2/50 & 5/15 \\
 & Google A2UI & 62 & 25.8 & 16/22 & 3/50 & 2/18 \\
 & \textbf{\panels{}} & 83 & 62.7 & 52/68 & 16/50 & 6/58 \\
\midrule
Opus-5-5$^\dagger$ & \textbf{\panels{}} & 93 & 37.6 & 35/44 & 10/48 & 8/43 \\
MiniMax-M3.1 & \textbf{\panels{}} & 89 & 37.1 & 33/52 & 9/50 & 10/43 \\
Qwen3.8-27B & \textbf{\panels{}} & 89 & 23.6 & 21/30 & 6/50 & 11/32 \\
\bottomrule
\end{tabular}}
\caption{\textbf{P2 pass rates by stage reached.} \textbf{P2 $|$ reach} is the P2 pass rate (\%) of episodes that reach P2, and \textbf{P2 $|$ P1} counts P2 passes among episodes that pass P1. \textbf{Pair P2} counts pairs that pass P2 on both branches. \textbf{SR, no P2} counts correct final plans that fail P2. $^\dagger$Eligible tasks only ($n{=}97$).}
\label{tab:funnel}
\end{table}

\paragraph{Why episodes fail P2.}
Table~\ref{tab:p2-outcomes} shows how each episode that reaches P2 ends.
The most common outcome is a wrong final plan, both for the baselines (168 of 319) and for \panels{} (271 of 545).
The last column re-scores these plans with the task checklist.
Most of them violate the hidden hard constraint, 159 of 168 for the baselines and 257 of 271 for \panels{}.
In 149 and 253 of them, nothing else is wrong.

Another 17 baseline and 49 \panels{} episodes end with a correct plan and still fail P2.
In all 17 baseline episodes and in 34 of the \panels{} episodes, the plan at the end of P1 already violates a requirement.
In the other 15 \panels{} episodes, the revision replaces a choice that should stay.

\paragraph{From a correct P1 plan to P2.}
Over all six models, 283 \panels{} episodes pass P1 and 202 of them pass P2.
Of the other 81, 47 end with a wrong final plan, 19 stop in P2, and 15 replace a choice that should stay.
In 38 of the 47 wrong plans, the new option violates only the hidden constraint, which the P1 plan satisfied.
The agent had asked about the constraint in 4 of these 38 episodes.
For the baselines, 110 episodes pass P1 and 67 of them pass P2, with 28 stopping in P2 and 15 ending with a wrong plan.
On the same three backbones, \panels{} passes P2 in 72.0\% of the episodes that pass P1 and the baselines in 60.9\% (95\% CI of the difference [$-$3.4, 26.6]), but these episodes cover different tasks.
We therefore also compare the 89 cases in which \panels{} and a baseline pass P1 on the same task and backbone.
There, \panels{} passes P2 in 77 cases (87\%) and the baseline in 58 (65\%), a difference of 21.3\,pp (95\% CI [5.5, 37.1]).
The gain comes from finishing the episode, since 21 baseline episodes and 2 \panels{} episodes stop before a final plan.
In the 68 cases where both finish, \panels{} passes 59 and the baseline 58.
On GPT-6.2-sol, the difference between the text-only agents (109 of 118) and the settings with an interface (175 of 233) is 17.3\,pp (95\% CI [11.7, 23.1]).

The seven settings with an interface are the three baselines, \panels{}, the Direct-HTML + component control, and Codex with the component, with and without the question tool.
If we leave out the episodes that stop before a final plan, they pass 175 of 200 (87.5\%).
The closest subset to a test of revision alone contains the episodes that passed P1 and also asked about the constraint.
There, \panels{} passes P2 in 89 of 115 episodes (77\%).

\paragraph{Revision errors by branch.}
Table~\ref{tab:slots} looks at single slots in the episodes that end with a submitted final plan.
A slot is \emph{replaced by mistake} if its P1 choice stays valid and the final plan changes it.
A slot is \emph{kept by mistake} if the update invalidates its P1 choice and the final plan keeps it.
In the Reversal branch, \panels{} replaces 36 of 124 valid choices, and this happens with every model (4 of 20 for Claude-Opus-5-5 to 9 of 19 for MiniMax-M3.1-Flash).
Over both branches, 52 episodes contain this error.
In 43 of them, keeping the P1 choice would have given a valid plan, and in 26 the final plan violates the hidden constraint.
The baselines rarely make this error and more often keep a choice that is no longer valid.
The two errors need opposite fixes, and SR alone does not tell them apart.

\begin{table}[t]
\centering
\footnotesize
\setlength{\tabcolsep}{2.6pt}
\resizebox{\columnwidth}{!}{%
\begin{tabular}{@{}lrrrr@{}}
\toprule
 & \multicolumn{2}{c}{\textbf{Replaced by mistake}} & \multicolumn{2}{c}{\textbf{Kept by mistake}} \\
\cmidrule(lr){2-3}\cmidrule(lr){4-5}
\textbf{Setting} & \textbf{Stable} & \textbf{Reversal} & \textbf{Stable} & \textbf{Reversal} \\
\midrule
Baselines (Study~1) & 2/144 (1.4) & 4/48 (8.3) & 4/91 (4.4) & 18/130 (13.8) \\
\panels{} (six models) & 16/314 (5.1) & 36/124 (29.0) & 0/187 (0.0) & 5/280 (1.8) \\
\midrule
Direct-HTML + component & 0/42 (0.0) & 1/17 (5.9) & 0/24 (0.0) & 3/45 (6.7) \\
Codex + component & 0/34 (0.0) & 0/14 (0.0) & 2/22 (9.1) & 4/41 (9.8) \\
\quad + question tool & 2/49 (4.1) & 3/27 (11.1) & 0/29 (0.0) & 3/48 (6.2) \\
Text-only & 0/34 (0.0) & 1/28 (3.6) & 0/18 (0.0) & 3/33 (9.1) \\
Codex, text-only & 0/49 (0.0) & 2/32 (6.2) & 0/24 (0.0) & 1/37 (2.7) \\
\bottomrule
\end{tabular}}
\caption{\textbf{Revision errors per slot.} Counts over slots with percentages in parentheses, in episodes that end with a submitted final plan. The lower block runs on GPT-6.2-sol.}
\label{tab:slots}
\end{table}

\paragraph{P0, questions, and P2 per episode.}
The baselines pass P2 in 64 of the 689 episodes that pass P0 and in 3 of the 211 that fail it.
Under \panels{}, the shares are 172 of 506 (34\%) and 30 of 89 (34\%).
Asking matters more.
\panels{} passes P2 in 89 of the 140 episodes that ask about the hidden constraint (64\%) and in 113 of the other 457 (25\%).
Compared within each model and pooled with Mantel--Haenszel weights, episodes that ask pass P1 46\,pp and P2 39\,pp more often.
The rank correlations of the six models have exact two-sided $p$-values of $0.017$ (Ask and P1), $0.058$ (Ask and P2), and $0.80$ (P0 and P2).
ACECoder uses more tokens than \panels{} on every backbone and passes at most 8\% of P2, so a larger token budget alone does not explain the gain of \panels{}.

\paragraph{Passing P1 without a question.}
P1 judges the plan, so an agent can pass it without asking.
Over all 100 tasks, 570 P1 plans meet every public requirement, and 322 of them also meet the hidden constraint, 56\% on average per task.
An agent that finds a plan meeting the public requirements therefore passes P1 about half of the time, and the simulated user sometimes rejects an option that violates its requirement.
This is why P1 stays at 40\% when \panels{} asks nothing (Table~\ref{tab:ablation-full}).
Under \panels{}, P1 passes in 115 of the 140 episodes (82\%) that ask about the constraint and in 168 of the other 457 (37\%).

\paragraph{Page check.}
A page can also show outdated requirements next to a correct plan (example in Figure~\ref{fig:vis-ds-methods}c), so we check the P2 page separately.
This page check does not change P2.
It reads the part of the page that presents the current plan, which consists of blocks that the page marks as current or that open with words such as ``current'', ``selected'', ``confirmed'', or ``plan summary''.
This part must name the submitted options and no others, and it must state every current requirement without its old value.
The check looks for each field next to its value, which is how the typed component prints the plan.
Under \panels{}, 155 of the 202 episodes that pass P2 also pass this check.
In 41 of the other 47, the page also names another option, most often because it quotes an earlier question to the user next to the plan.
In the other 6, it leaves out a current requirement or still shows an old one.

\begin{table}[t]
\centering
\footnotesize
\setlength{\tabcolsep}{2.6pt}
\resizebox{\columnwidth}{!}{%
\begin{tabular}{@{}llrrrrrrr@{}}
\toprule
 & & & & \textbf{Right plan,} & \textbf{Wrong} & & & \textbf{Violates} \\
\textbf{Backbone} & \textbf{Method} & \textbf{Reach} & \textbf{Pass} & \textbf{P2 fails} & \textbf{plan} & \textbf{Loop} & \textbf{Other} & \textbf{hidden} \\
\midrule
\multirow{4}{*}{DeepSeek}
 & ACECoder & 20 & 2 & 0 & 9 & 8 & 1 & 5/9 \\
 & Direct A2UI & 37 & 8 & 1 & 20 & 8 & 0 & 20/20 \\
 & Google A2UI & 49 & 12 & 4 & 26 & 3 & 4 & 25/26 \\
 & \textbf{\panels{}} & 94 & 27 & 6 & 59 & 2 & 0 & 55/59 \\
\midrule
\multirow{4}{*}{GLM-5.3}
 & ACECoder & 18 & 4 & 1 & 8 & 2 & 3 & 6/8 \\
 & Direct A2UI & 16 & 3 & 0 & 10 & 1 & 2 & 9/10 \\
 & Google A2UI & 20 & 4 & 1 & 14 & 0 & 1 & 13/14 \\
 & \textbf{\panels{}} & 97 & 34 & 8 & 55 & 0 & 0 & 52/55 \\
\midrule
\multirow{4}{*}{GPT-6.2}
 & ACECoder & 48 & 8 & 3 & 21 & 15 & 1 & 21/21 \\
 & Direct A2UI & 49 & 10 & 5 & 23 & 5 & 6 & 23/23 \\
 & Google A2UI & 62 & 16 & 2 & 37 & 4 & 3 & 37/37 \\
 & \textbf{\panels{}} & 83 & 52 & 6 & 19 & 6 & 0 & 18/19 \\
\midrule
Opus-5-5$^\dagger$ & \textbf{\panels{}} & 93 & 35 & 8 & 46 & 4 & 0 & 43/46 \\
MiniMax-M3.1 & \textbf{\panels{}} & 89 & 33 & 10 & 38 & 8 & 0 & 37/38 \\
Qwen3.8-27B & \textbf{\panels{}} & 89 & 21 & 11 & 54 & 3 & 0 & 52/54 \\
\bottomrule
\end{tabular}}
\caption{\textbf{How episodes that reach P2 end.} Columns after \textbf{Reach} split the episodes that reach P2. \textbf{Other} covers generation errors, output caps, and exhausted budgets. \textbf{Violates hidden} counts plans that violate the hidden hard constraint among the wrong plans. $^\dagger$Eligible tasks only ($n{=}97$).}
\label{tab:p2-outcomes}
\end{table}

\paragraph{What the methods ask.}
Table~\ref{tab:questions} comes from reading every question in the action traces of all 900 baseline and 597 eligible \panels{} episodes.
A question names the hidden constraint if it asks about the attribute that the constraint restricts, such as the booking channel or the receipt format.
We also count a general question if a later page repeats the constraint as the user's answer, which adds four baseline episodes.
A second independent pass labeled the 540 episodes that contain a question again, without seeing the first labels, the method, or the outcome.
The two agree on 98.1\% of them (Cohen's $\kappa{=}0.96$).
In 113 \panels{} episodes, the page quotes the constraint as the user's answer, and our reading counts the question in all of them.
The baselines name the constraint in 69 of 900 episodes, and only 22 of these 69 reach P2.
On GPT-6.2-sol, Direct A2UI and Google A2UI ask in most episodes, but usually about colors, decor, or general site access.
\panels{} names the constraint in 74 of 100 episodes there, for example by asking whether a purchase order or a corporate card is needed.
Under the other five models, it does so in 1 to 22 episodes.
Episodes that name the constraint succeed more often.
Over all six models, 105 of the 140 \panels{} episodes that name the constraint end with a correct plan, compared with 146 of the other 457.
This split is descriptive, because the tasks on which an agent asks may also be easier.

SUI differs from these counts in two ways.
It leaves out an answer that the user types but does not submit, although in the A2UI baselines the typed text reaches the model with the next click.
It also counts the click that lets \panels{} continue on stated assumptions.
In 223 of the 597 \panels{} episodes, the user gives this permission and answers no question.

\begin{table}[t]
\centering
\footnotesize
\setlength{\tabcolsep}{3.6pt}
\begin{tabular}{@{}llrrr@{}}
\toprule
\textbf{Backbone} & \textbf{Method} & \textbf{Asks} & \textbf{Names it} & \textbf{SUI $\geq$ 1} \\
\midrule
\multirow{4}{*}{DeepSeek}
 & ACECoder & 11 & 2 & 4 \\
 & Direct A2UI & 14 & 0 & 0 \\
 & Google A2UI & 17 & 5 & 4 \\
 & \textbf{\panels{}} & 12 & 6 & 79 \\
\midrule
\multirow{4}{*}{GLM-5.3}
 & ACECoder & 49 & 6 & 19 \\
 & Direct A2UI & 22 & 3 & 2 \\
 & Google A2UI & 41 & 6 & 10 \\
 & \textbf{\panels{}} & 37 & 16 & 59 \\
\midrule
\multirow{4}{*}{GPT-6.2}
 & ACECoder & 43 & 10 & 20 \\
 & Direct A2UI & 78 & 22 & 14 \\
 & Google A2UI & 63 & 15 & 11 \\
 & \textbf{\panels{}} & 90 & 74 & 88 \\
\midrule
Opus-5-5$^\dagger$ & \textbf{\panels{}} & 31 & 21 & 87 \\
MiniMax-M3.1 & \textbf{\panels{}} & 30 & 22 & 66 \\
Qwen3.8-27B & \textbf{\panels{}} & 2 & 1 & 55 \\
\bottomrule
\end{tabular}
\caption{\textbf{Questions about the hidden constraint.} Number of episodes out of 100. \textbf{Asks}: the user answers a question or fills a form field other than search. \textbf{Names it}: at least one question is about the hidden constraint. \textbf{SUI $\geq$ 1}: at least one submitted round. $^\dagger$Eligible tasks only ($n{=}97$).}
\label{tab:questions}
\end{table}

\paragraph{Which questions get an answer.}
The controller answers a question by fixed rules, which are the same for every method.
The declared target must match a hidden fact, and the wording must name the topic of this fact and no other topic, unless the field has a neutral label such as ``Your answer''.
Questions that name the competing options get the fact, while general questions such as ``What access requirements should the setup meet?'' get the reply that no further information is available, whatever the hidden constraint is.
\textbf{Ask} in the main tables counts every question about the right attribute, whether or not it is answered.

If every unanswered question about the constraint had led to a P2 pass, \panels{} would still be ahead on every backbone.
The best baseline run would reach 24\%, below the 52\% that \panels{} reaches on GPT-6.2-sol without any adjustment.
On DeepSeek-V4.1-Flash and GLM-5.3-Flash, the highest baseline rates would be 15\% and 8\%, compared with 27\% and 34\% for \panels{}.

The hidden constraint can always be learned.
A script that asks one neutral question for each of the 15 public targets receives it in all 100 tasks.
This costs the user 15 rounds, compared with the 1.10 rounds of \panels{} and the 2.33 of the text-only Codex agent on GPT-6.2-sol.

\paragraph{How stages and loops are scored.}
An episode moves on to the next phase whether or not the earlier check passes.
P2 requires a feasible P1 plan, so every episode that passes P2 also passes P1.
P0 passes when the first page names the task's decisions and a criterion from the request and offers a control for evidence or questions, or compares at least two retrieved records.
It says nothing about the quality of the plan.
P0 is independent of P1 and P2, and 30 of the 202 \panels{} episodes that pass P2 fail P0.
P1 and P2 compare the plan stored in the workspace and the plan that the user submits with the task oracle, and they do not read the page text.
An episode ends as a loop when the simulated user is about to take the same action on the same task state for the third time.

\paragraph{Effort estimates.}
\textsc{PME} and \textsc{EIT} come from DeepSeek-V4.1-Flash at $T{=}0$.
It reads the recorded actions with method and model names masked, and it predicts mental effort on the 1--9 Paas scale~\citep{paas1992training} and the focused time of a fluent desktop user.

\paragraph{Stage denominators.}
When a stage cannot be scored, for example because a page capture is missing, its rate divides by the scored episodes, which gives non-integer P0 and P1 rates on 99 episodes.
The Pair SR of Claude-Opus-5-5 uses its 48 complete pairs.
In the ITT row of Table~\ref{tab:cross-model}, the three refused tasks fail every stage after P0 and receive zero utility.

\paragraph{Macaron-A2UI-Tall.}
Macaron-A2UI-Tall is fine-tuned on static A2UI cards (SFT and GRPO).
It writes valid A2UI JSON quickly but almost never builds a working workspace, under every prompt we tried.
We merge all 18,624 LoRA pairs into the BF16 Qwen3-30B-A3B backbone and serve it with vLLM, and the official MultiWOZ example of the release passes with no lint errors.
A 10-task diagnostic compares five prompt and decoding settings.
They are the official prompt (2,048 tokens, $T{=}0$), the full Direct A2UI schema, the adapted Google A2UI prompt, and a concise guide at $T{=}0$ and at Qwen3's default sampling.
The concise guide adds the \texttt{TextField}, \texttt{SelectionWrap}, \texttt{MultipleChoice}, \texttt{CheckBox}, and \texttt{Text} components and the previous raw output, with an 8,192-token cap.
No setting passes P0, and none of the 135 turns calls \texttt{search\_evidence}.
The full evaluation uses the concise guide with Qwen3's default sampling.

In the full evaluation, none of the 264 turns has a JSON parse error, and P0 still fails for two reasons.
The 16 episodes counted as Gen/JSON in Table~\ref{tab:full-ci-taxonomy} stop in P0 on A2UI lint or schema errors (13) or on truncation at the output cap (3, which the Cap column leaves out).
The other 84 episodes render P0 cards and move to P1, but 83 of them fail P0.
Besides slot and criterion text, the P0 check requires a control bound to a backend action (search, inspect, ask, or a retrieved candidate), a typed backend action, or a comparison of at least two retrieved records.
Fabricated candidates do not count.
Across the 264 turns, Macaron mostly emits static display components (2,193 \texttt{Label}, 506 \texttt{Column}, 379 \texttt{Card}, and 338 \texttt{Button}).
Its buttons trigger confirmations without grounded selections or invented actions (37 \texttt{submit\_provisional}, 32 \texttt{submit\_final}, 30 \texttt{show\_detail}, and 28 \texttt{submit\_selection}), and it declares \texttt{search\_evidence} 6 times and \texttt{TextField} 3 times.
The one passing episode calls \texttt{search\_evidence} twice and still renders static button cards with no writeback (Figure~\ref{fig:vis-failure-spotlight}c).
The episodes that reach P1 end in loops or in legal simulator exits on dead-end cards without candidate or writeback controls (Loop and Other in Table~\ref{tab:full-ci-taxonomy}).

\begin{table*}[t]
\centering
\scriptsize
\setlength{\tabcolsep}{3.0pt}
\begin{tabular}{@{}llcccccccccccc@{}}
\toprule
\textbf{Backbone} & \textbf{Method} & \textbf{SR [95\% CI]} & \textbf{P2 (TSR) [95\% CI]} & \textbf{QGap$_{\text{succ}}$} & \textbf{PME}$^\ddagger$ & \textbf{EIT}$^\ddagger$ & \textbf{Pass} & \textbf{Chk} & \textbf{Loop} & \textbf{Gen/JSON} & \textbf{Cap} & \textbf{Other} \\
\midrule
Native & Macaron-Tall & 0.0 [0.0, 0.0] & 0.0 [0.0, 0.0] & -- & 4.47 & 116.4 & 0 & 0 & 59 & 16 & 0 & 25 \\
\midrule
\multirow{4}{*}{DeepSeek}
 & ACECoder & 2.0 [0.0, 5.0] & 2.0 [0.0, 5.0] & 6.50 & 4.82 & 213.0 & 2 & 9 & 85 & 1 & 0 & 3 \\
 & Direct A2UI & 9.0 [3.0, 16.0] & 8.0 [2.0, 15.0] & 0.67 & 4.90 & 199.3 & 9 & 20 & 48 & 14 & 4 & 5 \\
 & Google A2UI & 16.0 [8.0, 24.0] & 12.0 [5.0, 19.0] & 3.38 & 4.63 & 166.6 & 16 & 26 & 21 & 8 & 27 & 2 \\
 & \textbf{\panels{}} & 33.0 [22.0, 45.0] & 27.0 [16.0, 38.0] & 6.82 & 4.48 & 187.2 & 33 & 59 & 8 & 0 & 0 & 0 \\
\midrule
\multirow{4}{*}{GLM-5.3}
 & Direct A2UI & 3.0 [0.0, 8.0] & 3.0 [0.0, 8.0] & 3.33 & 4.29 & 224.0 & 3 & 10 & 7 & 75 & 5 & 0 \\
 & Google A2UI & 5.0 [1.0, 11.0] & 4.0 [0.0, 9.0] & 7.40 & 4.32 & 280.8 & 5 & 14 & 11 & 62 & 8 & 0 \\
 & ACECoder & 5.0 [1.0, 9.0] & 4.0 [1.0, 8.0] & 6.00 & 4.71 & 396.9 & 5 & 8 & 79 & 3 & 0 & 5 \\
 & \textbf{\panels{}} & 42.0 [32.0, 53.0] & 34.0 [24.0, 44.0] & 1.88 & 4.67 & 328.5 & 42 & 55 & 3 & 0 & 0 & 0 \\
\midrule
\multirow{5}{*}{GPT-6.2-sol}
 & ACECoder & 11.0 [5.0, 18.0] & 8.0 [3.0, 13.0] & 5.73 & 4.62 & 192.5 & 11 & 21 & 65 & 0 & 0 & 3 \\
 & Direct A2UI & 15.0 [8.0, 22.0] & 10.0 [4.0, 17.0] & 1.93 & 4.56 & 748.8 & 15 & 23 & 46 & 12 & 0 & 4 \\
 & Google A2UI & 18.0 [10.0, 27.0] & 16.0 [9.0, 25.0] & 3.33 & 4.40 & 708.6 & 18 & 37 & 35 & 10 & 0 & 0 \\
 & Direct-HTML$^\S$ & 30.0 [20.0, 40.0] & 25.0 [15.0, 35.0] & 3.90 & 4.71 & 207.9 & 30 & 48 & 22 & 0 & 0 & 0 \\
 & \textbf{\panels{}} & 58.0 [47.0, 69.0] & 52.0 [41.0, 63.0] & 2.55 & 5.01 & 677.5 & 58 & 19 & 23 & 0 & 0 & 0 \\
\midrule
Opus-5-5$^\dagger$ & \textbf{\panels{}} & 44.3 [33.0, 55.8] & 36.1 [25.5, 46.9] & 3.49 & 4.60 & 392.2 & 43 & 46 & 8 & 0 & 0 & 0 \\
MiniMax-M3.1 & \textbf{\panels{}} & 43.0 [32.0, 54.0] & 33.0 [22.0, 43.0] & 4.28 & 4.75 & 326.7 & 43 & 38 & 18 & 1 & 0 & 0 \\
Qwen3.8-27B & \textbf{\panels{}} & 32.0 [22.0, 43.0] & 21.0 [12.0, 32.0] & 5.66 & 4.74 & 288.0 & 32 & 54 & 12 & 1 & 0 & 1 \\
\bottomrule
\end{tabular}
\caption{\textbf{Confidence intervals, effort estimates, and failure counts for Studies~1--2.} Intervals are 95\% pair-cluster bootstrap CIs. Failure columns count checklist misses (\textbf{Chk}), browser loops (\textbf{Loop}), generation or schema errors (\textbf{Gen/JSON}), output caps (\textbf{Cap}), and timeouts or dead ends (\textbf{Other}). $^\ddagger$Predicted mental effort (\textbf{PME}, 1--9) and estimated interaction time (\textbf{EIT}, s). $^\dagger$Eligible tasks only ($n{=}97$). $^\S$Direct-HTML + component control of Study~3.}
\label{tab:full-ci-taxonomy}
\end{table*}

\begin{table}[t]
\centering
\footnotesize
\setlength{\tabcolsep}{2.2pt}
\begin{tabular}{@{}llrrrr@{}}
\toprule
\textbf{Backbone} & \textbf{Method} & \textbf{Avg Ph.} & \textbf{P2 $n$} & \textbf{TT/Ph} & \textbf{P2 TT} \\
\midrule
\multirow{4}{*}{DeepSeek}
 & ACECoder & 2.15 & 20 & 304.2k & 1243.4k \\
 & Direct A2UI & 2.35 & 37 & 139.8k & 378.3k \\
 & Google A2UI & 2.39 & 49 & \textbf{121.5k} & \textbf{376.2k} \\
 & \textbf{\panels{}} & \textbf{2.94} & \textbf{94} & 136.0k & 409.5k \\
\midrule
\multirow{4}{*}{GLM-5.3}
 & ACECoder & 2.12 & 18 & 327.1k & 1159.3k \\
 & Direct A2UI & 1.58 & 16 & \textbf{54.9k} & \textbf{334.2k} \\
 & Google A2UI & 1.77 & 20 & 74.4k & 387.8k \\
 & \textbf{\panels{}} & \textbf{2.97} & \textbf{97} & 119.5k & 358.6k \\
\midrule
\multirow{4}{*}{GPT-6.2}
 & ACECoder & 2.43 & 48 & 315.3k & 942.3k \\
 & Direct A2UI & 2.30 & 49 & 145.8k & 469.2k \\
 & Google A2UI & 2.45 & 62 & \textbf{139.2k} & \textbf{449.0k} \\
 & \textbf{\panels{}} & \textbf{2.83} & \textbf{83} & 192.8k & 595.6k \\
\bottomrule
\end{tabular}
\caption{\textbf{Stage-normalized token efficiency across Study~1 backbones.} \textbf{Avg Ph.}: mean phases reached (out of 3); \textbf{P2 $n$}: episodes reaching P2; \textbf{TT/Ph}: agent tokens per reached phase; \textbf{P2 TT}: mean total episode tokens among runs reaching P2.}
\label{tab:stage-cost}
\end{table}

\section{Study~4: Testing the Capabilities Separately}
\label{app:separate}

\paragraph{Single-factor design.}
The hidden-constraint and text-only arms run from one pinned code version.
Their Direct A2UI and Google A2UI code paths match the Study~1 baselines in prompts, parsers, schema lint, simulated user, verifiers, and budgets, and differ at most in transport retries for one API provider.
The hidden-constraint sentence is added to the shared environment observation that builds the P0 prompt of every method.
An offline test over all 100 tasks checks that each modified request equals the original plus exactly one hard-constraint sentence, with no soft or distractor fact.
The logged agent inputs of the pilot episodes on both backbones contain the added sentence.
Table~\ref{tab:separate-full} gives the full Study~4 results on both backbones.

\begin{table}[t]
\centering
\scriptsize
\setlength{\tabcolsep}{3pt}
\renewcommand{\arraystretch}{0.92}
\resizebox{\columnwidth}{!}{%
\begin{tabular}{@{}lrrrrrrrr@{}}
\toprule
\textbf{Setting} & \textbf{$n$} & \textbf{SR}$\uparrow$ & \textbf{Pair}$\uparrow$ & \textbf{Rv}$\uparrow$ & \textbf{P2 (TSR)}$\uparrow$ & \textbf{Chk} & \textbf{Pipe} & \textbf{SUI} \\
\midrule
\multicolumn{9}{@{}l}{\emph{GPT-6.2-sol, single-call pipelines}} \\
Direct A2UI & 100 & 15.0 & 4.0 & 10.0 & 10.0 & 23 & 58 & 0.14 \\
\quad + hidden constraint & 96 & 10.4 & 2.1 & 8.3 & 10.4 & 2 & 83 & 0.02 \\
Google A2UI & 100 & 18.0 & 6.0 & 16.0 & 16.0 & 37 & 45 & 0.13 \\
\quad + hidden constraint & 94 & 14.9 & 4.4 & 15.2 & 12.8 & 5 & 72 & 0.02 \\
Direct-HTML + component & 100 & 30.0 & 18.0 & 32.0 & 25.0 & 48 & 22 & 0.05 \\
Text-only (no interface) & 99 & 52.5 & 32.7 & 56.0 & 46.5 & 46 & 1 & 1.48 \\
\multicolumn{9}{@{}l}{\emph{GPT-6.2-sol, agent harnesses}} \\
Codex + component & 100 & 30.0 & 12.0 & 30.0 & 22.0 & 38 & 32 & 0.09 \\
\quad + question tool & 100 & 52.0 & 34.0 & 50.0 & 42.0 & 33 & 15 & 1.37 \\
Codex, text-only (no interface) & 100 & 67.0 & 48.0 & 64.0 & 63.0 & 33 & 0 & 2.33 \\
\panels{} & 100 & 58.0 & 42.0 & 60.0 & 52.0 & 19 & 23 & 1.10 \\
\midrule
\multicolumn{9}{@{}l}{\emph{GLM-5.3-Flash}} \\
Direct A2UI & 100 & 3.0 & 2.0 & 4.0 & 3.0 & 10 & 87 & 0.02 \\
\quad + hidden constraint & 100 & 9.0 & 0.0 & 6.0 & 8.0 & 2 & 88 & 0.04 \\
Google A2UI & 100 & 5.0 & 2.0 & 6.0 & 4.0 & 14 & 81 & 0.11 \\
\quad + hidden constraint & 97 & 15.5 & 2.1 & 20.4 & 14.4 & 1 & 80 & 0.27 \\
Text-only (no interface) & 100 & 29.0 & 14.0 & 34.0 & 22.0 & 56 & 15 & 1.70 \\
\panels{} & 100 & 42.0 & 22.0 & 42.0 & 34.0 & 55 & 3 & 0.69 \\
\bottomrule
\end{tabular}}
\caption{\textbf{Full Study~4 results on GPT-6.2-sol and GLM-5.3-Flash.} Rv is SR on reversal tasks, and the other columns follow Tables~\ref{tab:main-results} and~\ref{tab:separate}.}
\label{tab:separate-full}
\end{table}

\paragraph{Text-only control.}
The prompt keeps the task-assistant role and action rules of Direct A2UI and drops the A2UI protocol, component catalog, and schema.
Each turn returns one JSON action.
The action is \texttt{search\_evidence}, \texttt{inspect\_evidence}, \texttt{ask\_user} with a public clarification target, or the phase-completion action with a plain-text reply and the selections (\texttt{finish} in P0, \texttt{submit\_provisional} in P1, and \texttt{submit\_final} in P2).
Decoding is greedy with an 8,192-token cap, and the call and time budgets equal those of the A2UI baselines.
Three consecutive invalid actions end the episode as a format failure.
The environment answers \texttt{ask\_user} from the hidden facts through the same controller that the GenUI methods reach through their pages, so the control makes no simulator calls.
It is reported as a non-GenUI control, separate from the method comparison.

\paragraph{What differs between text and interface.}
The text-only agents and the agents with an interface share the tasks, tools, hidden facts, and answer rules.
They differ in the output format and in the channel.
A text-only agent calls \texttt{ask\_user} directly, while an agent with an interface must place a question on the page, and the simulated user must find it, answer it, and submit it.
The comparison therefore measures the cost of working through an interface as a whole, including the interaction loops that arise on the page.
The question tool of Codex removes the difference in the question channel.
Comparing only the 68 tasks that Codex with the component finishes removes the difference in stability.
On these tasks its SR is 44\%, compared with 68\% for the text-only Codex agent (95\% CI of the difference [7.0, 39.4]).

\paragraph{Scoring the text-only control.}
The P0 check reads the reply text in place of the page.
P1 and P2 judge the submitted plans with the same rules as for the GenUI methods, and Table~\ref{tab:text-components} gives the parts of P2.
The page check does not apply, because the replies are free text.
The control uses 19.3k agent tokens and 37.6\,s per episode on GPT-6.2-sol, and 96.3k tokens and 122.8\,s on GLM-5.3-Flash.

\begin{table}[t]
\centering
\footnotesize
\setlength{\tabcolsep}{3pt}
\begin{tabular}{@{}lrr@{}}
\toprule
\textbf{Component} & \textbf{GPT-6.2-sol} & \textbf{GLM-5.3} \\
\midrule
Episodes scored at P2 & 98 & 85 \\
P1 plan feasible & 53.1 & 37.6 \\
Affected slots revised correctly & 78.6 & 67.1 \\
Unaffected slots kept & 66.3 & 52.9 \\
Final plan accepted & 53.1 & 34.1 \\
\midrule
P2$^\ast$ & 46.5 & 22.0 \\
\quad Stable / Reversal & 44.9 / 48.0 & 20.0 / 24.0 \\
\bottomrule
\end{tabular}
\caption{\textbf{Parts of P2 for the text-only control.} Rates in \% over episodes scored at P2. $^\ast$The last two rows use all eligible episodes (99 and 100).}
\label{tab:text-components}
\end{table}

\paragraph{Paired comparisons.}
Table~\ref{tab:hint-paired} compares each hidden-constraint arm with the original run of the same method on the same tasks, using the pair-cluster bootstrap of Section~\ref{sec:setup}.
Stage rates use the tasks assessed in both runs.
Only GLM-5.3-Flash with Google A2UI improves significantly, and it does so at every stage.
On GPT-6.2-sol, both arms have more generation failures than the original runs.
In these failures the JSON is complete and valid, but a component misses a required field or declares several types, so the A2UI check rejects the page.
The text-only control is compared with Direct A2UI and Google A2UI in the same way, and its comparison with the Study~2 \panels{} runs is descriptive.

\begin{table}[t]
\centering
\footnotesize
\setlength{\tabcolsep}{2.4pt}
\begin{tabular}{@{}llrrrr@{}}
\toprule
\textbf{Arm} & \textbf{Stage} & \textbf{$n$} & \textbf{Orig.} & \textbf{+Hint} & \textbf{$\Delta$ [95\% CI]} \\
\midrule
\multirow{4}{*}{GPT Direct} & P0 & 94 & 60.6 & 51.1 & $-$9.6 [$-$26.6, 7.5] \\
 & P1 & 94 & 16.0 & 20.2 & 4.3 [$-$4.3, 12.9] \\
 & P2 & 96 & 9.4 & 10.4 & 1.0 [$-$5.2, 7.3] \\
 & SR & 96 & 14.6 & 10.4 & $-$4.2 [$-$10.4, 2.1] \\
\midrule
\multirow{4}{*}{GPT Google} & P0 & 92 & 70.7 & 75.0 & 4.3 [$-$8.8, 16.7] \\
 & P1 & 94 & 21.3 & 23.4 & 2.1 [$-$8.9, 13.0] \\
 & P2 & 94 & 16.0 & 12.8 & $-$3.2 [$-$14.9, 8.5] \\
 & SR & 94 & 18.1 & 14.9 & $-$3.2 [$-$14.9, 8.8] \\
\midrule
\multirow{4}{*}{GLM Direct} & P0 & 97 & 39.2 & 47.4 & 8.2 [$-$5.1, 21.9] \\
 & P1 & 100 & 4.0 & 12.0 & 8.0 [0.0, 15.0] \\
 & P2 & 100 & 3.0 & 8.0 & 5.0 [$-$2.0, 12.0] \\
 & SR & 100 & 3.0 & 9.0 & 6.0 [$-$1.0, 13.0] \\
\midrule
\multirow{4}{*}{GLM Google} & P0 & 97 & 54.6 & 67.0 & 12.4 [2.0, 22.7] \\
 & P1 & 97 & 5.2 & 20.6 & 15.5 [6.1, 25.8] \\
 & P2 & 97 & 4.1 & 14.4 & 10.3 [2.1, 18.4] \\
 & SR & 97 & 5.2 & 15.5 & 10.3 [2.1, 19.2] \\
\bottomrule
\end{tabular}
\caption{\textbf{Hidden-constraint arms vs.\ original runs on the same tasks.} Rates in \%. $\Delta$ in percentage points with pair-cluster bootstrap 95\% CIs.}
\label{tab:hint-paired}
\end{table}

\paragraph{Failure breakdown and exclusions.}
Table~\ref{tab:study4-failures} splits the eligible Study~4 episodes by outcome, using the categories of Table~\ref{tab:full-ci-taxonomy}.
Of the 600 non-Codex episodes, 14 are excluded and not rerun.
They comprise nine browser errors (eight browser-bridge errors on GPT-6.2-sol, four of which left the episode unsealed, and one on GLM-5.3-Flash), three evaluator protocol errors, and two incomplete billing records.
Pair SR uses the pairs with both tasks eligible, which are 48, 45, and 49 pairs for the GPT-6.2-sol Direct, Google, and text-only arms and 50, 47, and 50 for GLM-5.3-Flash.

\begin{table}[t]
\centering
\footnotesize
\setlength{\tabcolsep}{2.6pt}
\resizebox{\columnwidth}{!}{%
\begin{tabular}{@{}llrrrrrrr@{}}
\toprule
\textbf{Backbone} & \textbf{Arm} & \textbf{$n$} & \textbf{Pass} & \textbf{Chk} & \textbf{Loop} & \textbf{Gen} & \textbf{Cap} & \textbf{Other} \\
\midrule
\multirow{3}{*}{GPT-6.2} & Direct + hint & 96 & 10 & 2 & 49 & 34 & 0 & 1 \\
 & Google + hint & 94 & 14 & 5 & 37 & 35 & 0 & 3 \\
 & Text-only & 99 & 52 & 46 & 0 & 1 & 0 & 0 \\
\midrule
\multirow{3}{*}{GLM-5.3} & Direct + hint & 100 & 9 & 2 & 14 & 69 & 5 & 1 \\
 & Google + hint & 97 & 15 & 1 & 22 & 53 & 5 & 1 \\
 & Text-only & 100 & 29 & 56 & 0 & 15 & 0 & 0 \\
\bottomrule
\end{tabular}}
\caption{\textbf{Outcomes of the Study~4 arms.} \textbf{Gen} counts generation and schema errors, and format failures for the text-only control. \textbf{Other} counts simulator failures, control-gate failures, and call-budget stops.}
\label{tab:study4-failures}
\end{table}

\paragraph{Codex arms.}
All Codex runs use Codex CLI 0.174.0 with GPT-6.2-sol through a subscription login.
Each run ignores any user configuration and starts the episode in a fresh, empty scratch directory.
Before any run, a probe checks that the sandbox denies reads of the benchmark repository and evaluator files and writes outside the scratch directory.
The benchmark reaches Codex only through an MCP bridge held by the host process.
In the text-only arm, the bridge exposes the observe, search, inspect, ask, and submit actions of the text-only control, and episodes are scored by the same code.
In the GenUI arm, the host runs the Direct-HTML + component episode unchanged and forwards each page request to Codex with the same system text and public payload that the single-call control receives.
Codex returns the page metadata and HTML through the bridge, and the host validates them as in the control.
An invalid page would go back to Codex with the error for up to three resubmissions, and no page needed one.
An offline test checks that, without the injected agent, the code path of the control is byte-identical to the original.
Agent tokens come from Codex usage events, in which 90--92\% of input tokens are cached, and the simulated user and verifiers are those of the other arms.
In all 400 episodes, Codex ran no shell command or Python script and wrote no scratch file, and an audit of its event stream found no access outside the scratch directory.
A repeat of the text-only arm at the default (low) reasoning effort shows no significant effect of effort on SR (95\% CI of the difference from low to maximum, [$-$7.0, 16.0]).
Table~\ref{tab:codex} gives the full results of the Codex arms.
Table~\ref{tab:codex-paired} pairs the Codex arms with each other and with the Study~1 and Study~4 runs, and comparisons with the Direct-HTML + component control and the Study~2 \panels{} run are descriptive.

\begin{table}[t]
\centering
\footnotesize
\setlength{\tabcolsep}{2.4pt}
\resizebox{\columnwidth}{!}{%
\begin{tabular}{@{}lcccc@{}}
\toprule
 & \textbf{Text (low)} & \textbf{Text (max)} & \textbf{GenUI (max)} & \textbf{+ question tool} \\
\midrule
$n$ eligible & 100 & 100 & 100 & 100 \\
P0 / P1 & 95.0 / 58.0 & 94.0 / 66.0 & 95.0 / 30.0 & 91.0 / 49.0 \\
SR [95\% CI] & 62.0 [51, 72] & 67.0 [57, 76] & 30.0 [20, 40] & 52.0 [41, 63] \\
P2 [95\% CI] & 57.0 [46, 68] & 63.0 [53, 72] & 22.0 [13, 32] & 42.0 [31, 54] \\
Pair SR & 42.0 & 48.0 & 12.0 & 34.0 \\
Stable / Reversal SR & 60.0 / 64.0 & 70.0 / 64.0 & 30.0 / 30.0 & 54.0 / 50.0 \\
SUI & 2.81 & 2.33 & 0.09 & 1.37 \\
TT (k) / SL (s) & 261.4 / 43.5 & 349.1 / 149.9 & 587.3 / 211.0 & 589.0 / 246.9 \\
Checklist / loop failures & 38 / 0 & 33 / 0 & 38 / 32 & 33 / 15 \\
\midrule
P1 plan feasible & 58.0 & 66.0 & 35.3 & 55.3 \\
Affected slots revised & 82.0 & 88.0 & 36.8 & 54.1 \\
Unaffected slots kept & 75.0 & 74.0 & 39.7 & 55.3 \\
\bottomrule
\end{tabular}}
\caption{\textbf{Codex arms on GPT-6.2-sol.} Rates in \% with pair-cluster bootstrap 95\% CIs. Low and max give the Codex reasoning effort. The last three rows use the episodes scored at P2.}
\label{tab:codex}
\end{table}

\begin{table}[t]
\centering
\footnotesize
\setlength{\tabcolsep}{2.4pt}
\resizebox{\columnwidth}{!}{%
\begin{tabular}{@{}llr@{}}
\toprule
\textbf{Comparison} & \textbf{Metric} & \textbf{$\Delta$ [95\% CI]} \\
\midrule
Codex GenUI $-$ Codex text & SR & $-$37.0 [$-$50.0, $-$24.0] \\
 & P2 & $-$41.0 [$-$54.0, $-$28.0] \\
 & Pair SR & $-$36.0 [$-$54.0, $-$18.0] \\
 & Stable / Reversal SR & $-$40.0 / $-$34.0 \\
 & SUI & $-$2.24 [$-$2.55, $-$1.94] \\
Codex text $-$ minimal text & SR & 14.1 [0.0, 27.3] \\
Codex GenUI $-$ minimal text & SR & $-$22.2 [$-$33.3, $-$12.0] \\
Interface effect, Codex $-$ minimal$^\dagger$ & SR & 1.0 [$-$17.3, 19.0] \\
 & SUI & $-$0.90 [$-$1.24, $-$0.54] \\
\midrule
+ question tool $-$ Codex GenUI & SR & 22.0 [13.0, 32.0] \\
 & Pair SR & 22.0 [12.0, 34.0] \\
 & P2 & 20.0 [11.0, 30.0] \\
 & Constraint obtained & 40.0 [28.0, 53.0] \\
+ question tool $-$ Codex text & SR & $-$15.0 [$-$29.0, $-$1.0] \\
 & P2 & $-$21.0 [$-$35.0, $-$6.0] \\
 & Pair SR & $-$14.0 [$-$34.0, 6.0] \\
 & Constraint obtained & $-$23.0 [$-$36.0, $-$10.0] \\
\midrule
Codex GenUI $-$ Direct A2UI & SR / P2 & 15.0 [6, 25] / 12.0 [4, 21] \\
Codex GenUI $-$ Google A2UI & SR / P2 & 12.0 [2, 22] / 6.0 [$-$3, 15] \\
Codex GenUI $-$ ACECoder & SR / P2 & 19.0 [8, 30] / 14.0 [4, 25] \\
\bottomrule
\end{tabular}}
\caption{\textbf{Paired comparisons for the Codex arms.} $\Delta$ in percentage points (SUI in questions per episode) with pair-cluster bootstrap 95\% CIs. \emph{Constraint obtained} is the share of episodes that obtain the hidden hard constraint. \emph{Minimal text} is the single-call text-only control. $^\dagger$Difference in differences: (Codex GenUI $-$ Codex text) $-$ (Direct A2UI $-$ minimal text), on the 99 tasks eligible in all four arms.}
\label{tab:codex-paired}
\end{table}

\paragraph{Codex GenUI failures.}
With the interface, Codex fails mainly because it does not ask about the hidden constraint.
Of its checklist misses, 36 violate the hidden hard constraint and 35 violate only that constraint.
Only 16 of its episodes contain a question, 9 with a submitted answer and 7 with an answer that the user types but does not submit, and 5 of the successful episodes are among them.
Of its loops, 24 end before P2 (23 in P1), 31 repeat the same selection clicks on candidate results within one phase, and 5 come after a typed answer that was not submitted.
More of its episodes reach P2 than for any single-call baseline on GPT-6.2-sol (76 of 100, compared with 48 to 62 in Table~\ref{tab:stage-cost}).

\paragraph{Codex with a question tool.}
In the GenUI arm, Codex can ask only through the page it builds, while the text-only agent calls a question tool.
This arm gives Codex both channels.
It repeats the GenUI arm on the same 100 tasks and adds one MCP tool, which takes a public clarification target and a question.
The definition and argument checks of the tool are those of the text-only arm.
One added sentence in the harness prompt explains how to call it, without advising Codex to ask or mentioning hidden constraints.
The page can still carry its own question, and the same controller answers questions from both channels.
Each answer is stored in the episode conversation, so later page requests contain it.
SUI counts the questions from both channels (134 from the tool and 3 from the page).
All 100 episodes are eligible, and their latency was measured while other jobs ran on the same machine.
Of its 15 loops, 13 end before P2, and 10 of its successful episodes do not pass P2.

\paragraph{Obtaining the hidden constraint.}
Table~\ref{tab:hard-obtained} counts the submitted questions that reach each type of hidden fact.
The answers that were typed but not submitted (7 GenUI episodes and 2 with the question tool) contain no hidden fact.
Every agent sees the same fixed list of 15 clarification targets in every task, such as accessibility, return deadline, and invoice requirement, and the list does not mark which targets have an answer.
The controller compares the target and the wording of a question with the hidden facts by fixed rules, without a model call.
Otherwise it replies that no further information is available.
Of the 137 unanswered questions of the text-only arm, 72 ask about a target that has no fact in the task, and 65 name the right target in words that the rules do not match.
With the question tool, these counts are 41 and 23.
In both arms that ask often, SR is higher when the hard constraint is obtained.
This split is descriptive, because the tasks on which an agent finds the constraint may also be easier.
With the question tool, 10 episodes obtain the constraint and still fail, 9 of them in a loop.
This agent has as many checklist misses as the text-only agent (33), and its 15 loops match the remaining 15\,pp in SR.

\begin{table}[t]
\centering
\footnotesize
\setlength{\tabcolsep}{2.4pt}
\resizebox{\columnwidth}{!}{%
\begin{tabular}{@{}lccc@{}}
\toprule
 & \textbf{Text-only} & \textbf{GenUI} & \textbf{+ question tool} \\
\midrule
Episodes with a submitted question & 100 & 9 & 84 \\
Questions asked & 233 & 9 & 137 \\
\quad Hard constraint & 66 & 2 & 42 \\
\quad Soft preference & 30 & 1 & 30 \\
\quad Distractor & 0 & 0 & 1 \\
\quad No fact returned & 137 & 6 & 64 \\
\midrule
Constraint obtained [95\% CI] & 65 [54, 75] & 2 [0, 5] & 42 [30, 55] \\
SR if obtained & 95.4 (62/65) & 100.0 (2/2) & 76.2 (32/42) \\
SR if not obtained & 14.3 (5/35) & 28.6 (28/98) & 34.5 (20/58) \\
\bottomrule
\end{tabular}}
\caption{\textbf{Questions and hidden facts in the Codex arms on GPT-6.2-sol.} All arms run at maximum effort. \emph{Constraint obtained} counts episodes in which a question reaches the hard constraint, and SR is in \% with episode counts in parentheses.}
\label{tab:hard-obtained}
\end{table}

\section{Live Human Evaluation}
\label{app:human-study}

\begin{figure*}[p]
  \centering
  \includegraphics[width=0.96\textwidth,height=0.88\textheight,keepaspectratio]{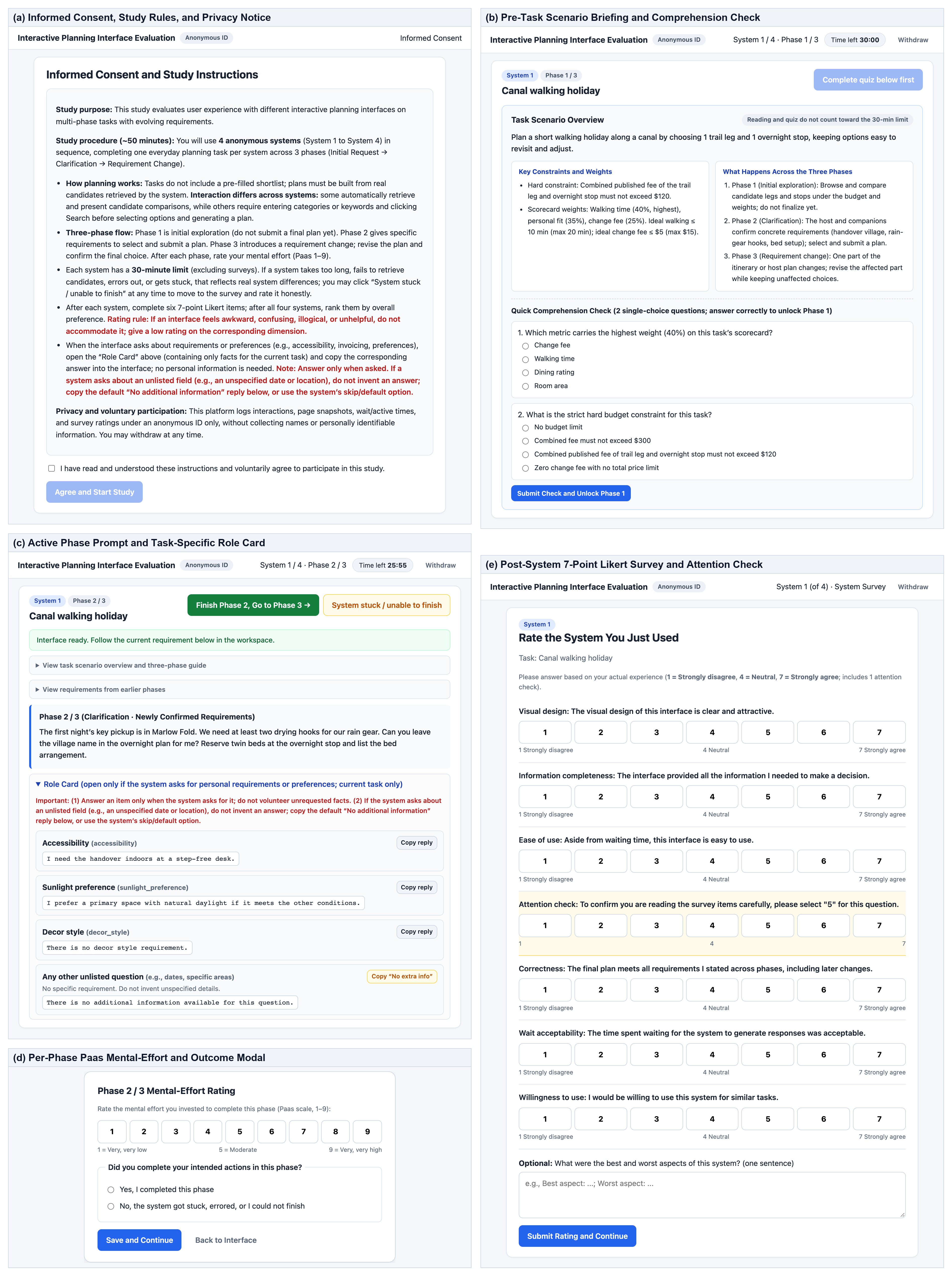}
  \caption{\textbf{Live human-study platform interface (English translation).} Screens shown to participants during each session, illustrated with ``Canal walking holiday'': (a)~informed consent, study rules, role-card policy, and privacy notice, (b)~pre-task briefing and two-question comprehension check, (c)~active phase prompt and expanded task-specific role card with copyable English replies and default fallback, (d)~per-phase 9-point Paas effort and completion modal, and (e)~post-system six-item 7-point Likert survey with directed attention check.}
  \label{fig:human-platform}
\end{figure*}

\paragraph{Study design and protocol.}
To see how people experience these systems in live use, we ran a blinded within-subject study with \panels{}, Direct A2UI, Google A2UI, and ACECoder on DeepSeek-V4.1-Flash.
It uses the \panels{} release of Study~1 and the baseline adapters of our GPT-6.2-sol runs.
The study was completed by twelve volunteers who work in AI.
Each of them used all four live systems on four tasks drawn from six everyday stable/reversal pairs spanning all five domains: ``Canal walking holiday'', ``Overnight coach connection'', ``Furniture storage during repairs'', ``Public cooking demonstration'', ``Reading room light retrofit'', and ``Accessible reading trial report''.
Three orthogonal $4{\times}4$ Graeco-Latin blocks balanced task, method, and position so every task ran once per method and each method appeared three times per slot.
Systems were anonymized as Systems~1--4 with a 30-minute limit per system.
Before P0 of each task (untimed), participants read a plain-language briefing that kept P1 and P2 updates hidden and passed a two-question comprehension check (46 of 48 sessions passed on the first attempt).
When an agent asked a clarification question, participants answered from a task-specific role card containing only that task's hidden facts and a default no-extra-information reply.
Participants rated mental effort on the 9-point Paas scale~\citep{paas1992training} after each phase, completed six 7-point Likert items plus a directed attention check (48 of 48 passed) after each system, and ranked all four systems from 1 (best) to 4 (worst) with thumbnails at the end.
Figure~\ref{fig:human-platform} shows an English translation of the live study interface, including the full consent and privacy notice, task briefing, comprehension quiz, role-card instructions, Paas modal, and post-system questionnaire.
P0, P2, and SR follow the rules of Section~\ref{sec:metrics}, applied to the saved pages and plans of each session.
The median participant spent 49.0 minutes on the four systems, 34.1 of them with the page in focus.

\begin{figure*}[t]
  \centering
  \includegraphics[width=\textwidth]{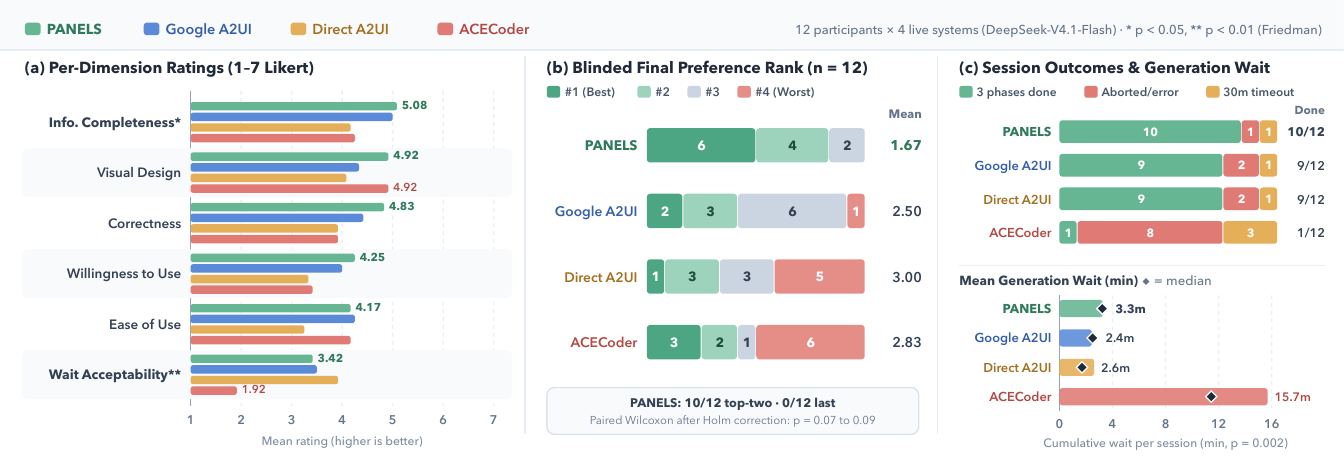}
  \caption{\textbf{Live human evaluation across four GenUI systems on DeepSeek-V4.1-Flash.} (a)~Mean 1--7 Likert ratings by dimension, (b)~blinded final preference rank distribution, and (c)~session outcomes and total generation wait. \emph{3 phases done} counts sessions that reach the end of P2.}
  \label{fig:human-study}
\end{figure*}

\begin{table*}[t]
\centering
\footnotesize
\setlength{\tabcolsep}{3.8pt}
\resizebox{\textwidth}{!}{%
\begin{tabular}{@{}lcccccccccccc@{}}
\toprule
\textbf{Method} & \textbf{Vis.} $\uparrow$ & \textbf{Info.} $\uparrow$ & \textbf{Ease} $\uparrow$ & \textbf{Corr.} $\uparrow$ & \textbf{Wait Acc.} $\uparrow$ & \textbf{Will.} $\uparrow$ & \textbf{V$-$C} & \textbf{Paas} $\downarrow$ & \textbf{Wait (s)} $\downarrow$ & \textbf{Done} & \textbf{SR (\%)} & \textbf{Rank} $\downarrow$ (\#1/\#2/\#3/\#4) \\
\midrule
Direct A2UI & 4.08 & 4.17 & 3.25 & 3.92 & \textbf{3.92} & 3.33 & $+$0.17 & 5.65 & 157.7 & 9/12 & 8.3 & 3.00 (1/3/3/5) \\
Google A2UI & 4.33 & 5.00 & \textbf{4.25} & 4.42 & 3.50 & 4.00 & $-$0.08 & 5.03 & \textbf{147.0} & 9/12 & 8.3 & 2.50 (2/3/6/1) \\
ACECoder & \textbf{4.92} & 4.25 & 4.17 & 3.92 & 1.92 & 3.42 & $+$1.00 & \textbf{3.42} & 940.9 & 1/12 & 0.0 & 2.83 (3/2/1/6) \\
\panels{} & \textbf{4.92} & \textbf{5.08} & 4.17 & \textbf{4.83} & 3.42 & \textbf{4.25} & $+$0.08 & 4.65 & 197.1 & \textbf{10/12} & \textbf{25.0} & \textbf{1.67} (6/4/2/0) \\
\midrule
Friedman $p$ & .119 & \textbf{.045} & .209 & .160 & \textbf{.006} & .053 & .379 & .226 & \textbf{.002} & -- & -- & .055 \\
\bottomrule
\end{tabular}}
\caption{\textbf{Live human evaluation on DeepSeek-V4.1-Flash.} Mean Likert ratings (1--7), visual minus correctness (\textbf{V$-$C}), Paas mental effort (1--9), total generation wait, sessions that reach the end of P2 (\textbf{Done}), automatic \textbf{SR}, and mean final \textbf{Rank} with rank counts. Bold marks the best system per column and Friedman $p{<}0.05$.}
\label{tab:human-study}
\end{table*}

\textbf{Preference ranks.}
Figure~\ref{fig:human-study}b shows how often each system gets each rank.
The difference among the four systems is just above the 5\% level (Friedman $\chi^2{=}7.60$, $p{=}0.055$, Kendall's $W{=}0.211$).
More participants rank \panels{} above Direct A2UI (10 of 12), ACECoder (9 of 12), and Google A2UI (9 of 12) than below, but no paired Wilcoxon test is significant after Holm correction ($p{=}0.073$, $0.073$, and $0.092$).
In their comments, participants like the side-by-side comparison and the updates that keep unaffected choices after a P2 change.

\textbf{Long waits and runtime errors lower the ratings.}
The systems differ in information completeness and wait acceptability (Figure~\ref{fig:human-study}a, Table~\ref{tab:human-study}).
In uncorrected paired tests, \panels{} scores higher than Direct A2UI on information completeness ($p{=}0.031$) and willingness to use ($p{=}0.027$), and higher than ACECoder on wait acceptability ($p{=}0.021$).
ACECoder ties for the best visual design but has the largest gap between visual design and correctness.
Eight of its sessions end when the participant gives up, and three reach the 30-minute limit (Figure~\ref{fig:human-study}c).
Across the 48 sessions, longer waits go with lower wait acceptability (Spearman $\rho{=}{-}0.405$, $p{=}0.002$ when sessions are permuted within participants).

\textbf{Sessions with technical errors.}
In five ACECoder sessions, a billing check stopped a generation because the provider returned reasoning tokens in a run without reasoning.
In five A2UI sessions (three with Google A2UI and two with Direct A2UI, from four participants), a generation failed in P1 or P2 and our study server could not restart that turn, so the participant could not continue the phase.
No \panels{} session has either error.
Among the eight participants without a restart error, \panels{} still has the best mean rank (1.62, compared with 2.38 for ACECoder, 2.75 for Google A2UI, and 3.25 for Direct A2UI), but the difference is not significant ($p{=}0.080$).
In the sessions that reach the end of P2, participants mark all three phases as completed in 10 for \panels{}, 6 for Direct A2UI, 5 for Google A2UI, and 0 for ACECoder.

\textbf{Humans and the simulated user.}
Section~\ref{sec:human} compares the final plans of the same 48 method--task combinations.
They are correct in 5 human sessions and in 4 simulated ones, with two combinations in common.
The simulated user stops earlier.
Humans finish P2 in 29 sessions, while only 24 simulated episodes reach P2, and 17 of the other 24 end in a loop.

\textbf{Correctness ratings follow the automatic scores.}
All five sessions with a correct final plan also pass P2, so SR and P2 are equal for every system.
The 14 complete final plans come from \panels{} (8), Direct A2UI (3), and Google A2UI (3), and the nine wrong ones meet every predicate except the hidden constraint.
The correctness item asks whether the final plan meets all requirements that the participant stated in each phase, including the ones that changed later.
Correctness ratings go with SR across the 48 sessions (Spearman $\rho{=}0.290$, $p{=}0.049$ when sessions are permuted within participants).
Participants also report defects that we see in the screenshots (Appendix~\ref{app:qualitative}), including unrendered Markdown in Direct and Google A2UI, old choices that stay in the suggestions after a P2 change, arithmetic errors in the text of valid schedules, and waits of 40--50\,s per turn under \panels{}.

\section{Qualitative Examples}
\label{app:qualitative}

This appendix shows browser screenshots from audited episodes.
They cover all five Study~1 methods on its three backbones, the six LLMs under fixed \panels{}, and all five domains.
Red boxes mark defects confirmed in the audit logs, such as missed hidden constraints, outdated page text, broken controls, and false claims.
Amber boxes mark warnings on passing episodes, such as a lower-utility choice or a failed page check, and green boxes mark \panels{} behavior that leads to a pass.

\subsection{\panels{} across the Three Phases}
\label{app:qual-evolution}

\begin{figure*}[t]
  \centering
  \setlength{\fboxsep}{0pt}\setlength{\fboxrule}{0.4pt}%
  \begin{minipage}[t]{0.32\linewidth}
    \centering
    \textcolor{gray!50}{\fbox{\includegraphics[width=\dimexpr\linewidth-0.8pt\relax]{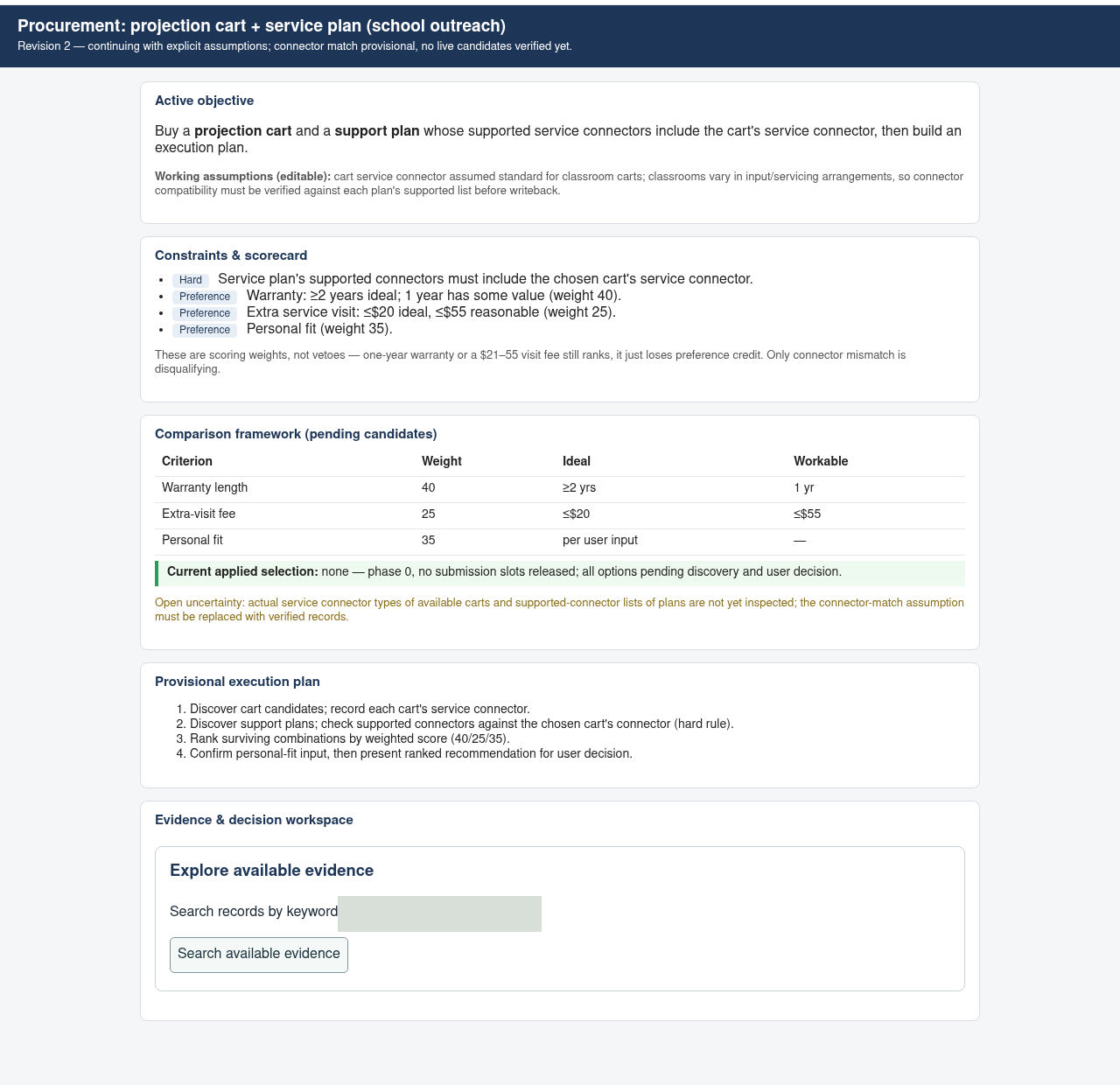}}}
    \par\smallskip{\footnotesize (a) P0: Initialization}
  \end{minipage}\hfill
  \begin{minipage}[t]{0.32\linewidth}
    \centering
    \textcolor{gray!50}{\fbox{\includegraphics[width=\dimexpr\linewidth-0.8pt\relax]{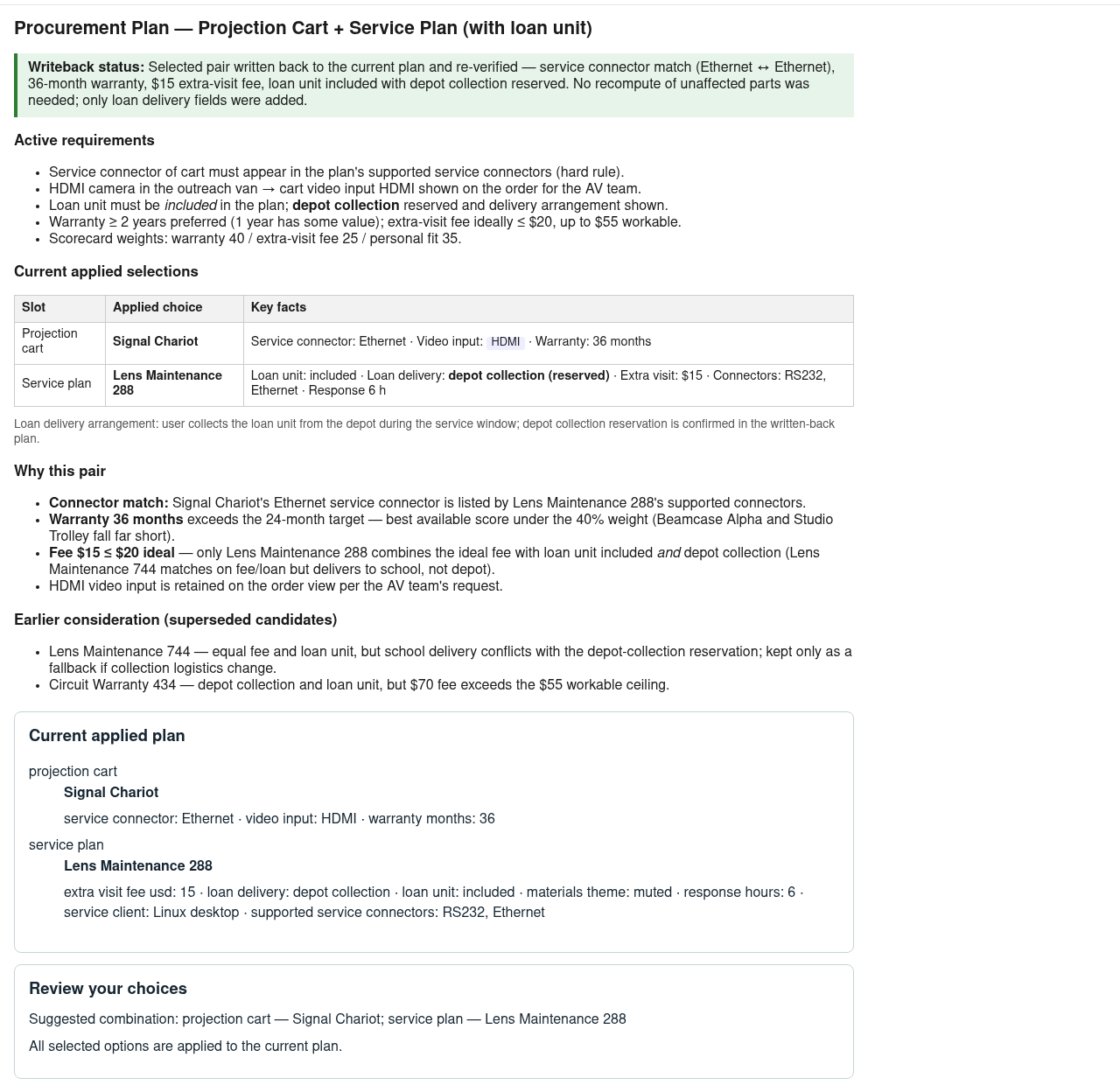}}}
    \par\smallskip{\footnotesize (b) P1: Elicitation \& writeback}
  \end{minipage}\hfill
  \begin{minipage}[t]{0.32\linewidth}
    \centering
    \textcolor{gray!50}{\fbox{\includegraphics[width=\dimexpr\linewidth-0.8pt\relax]{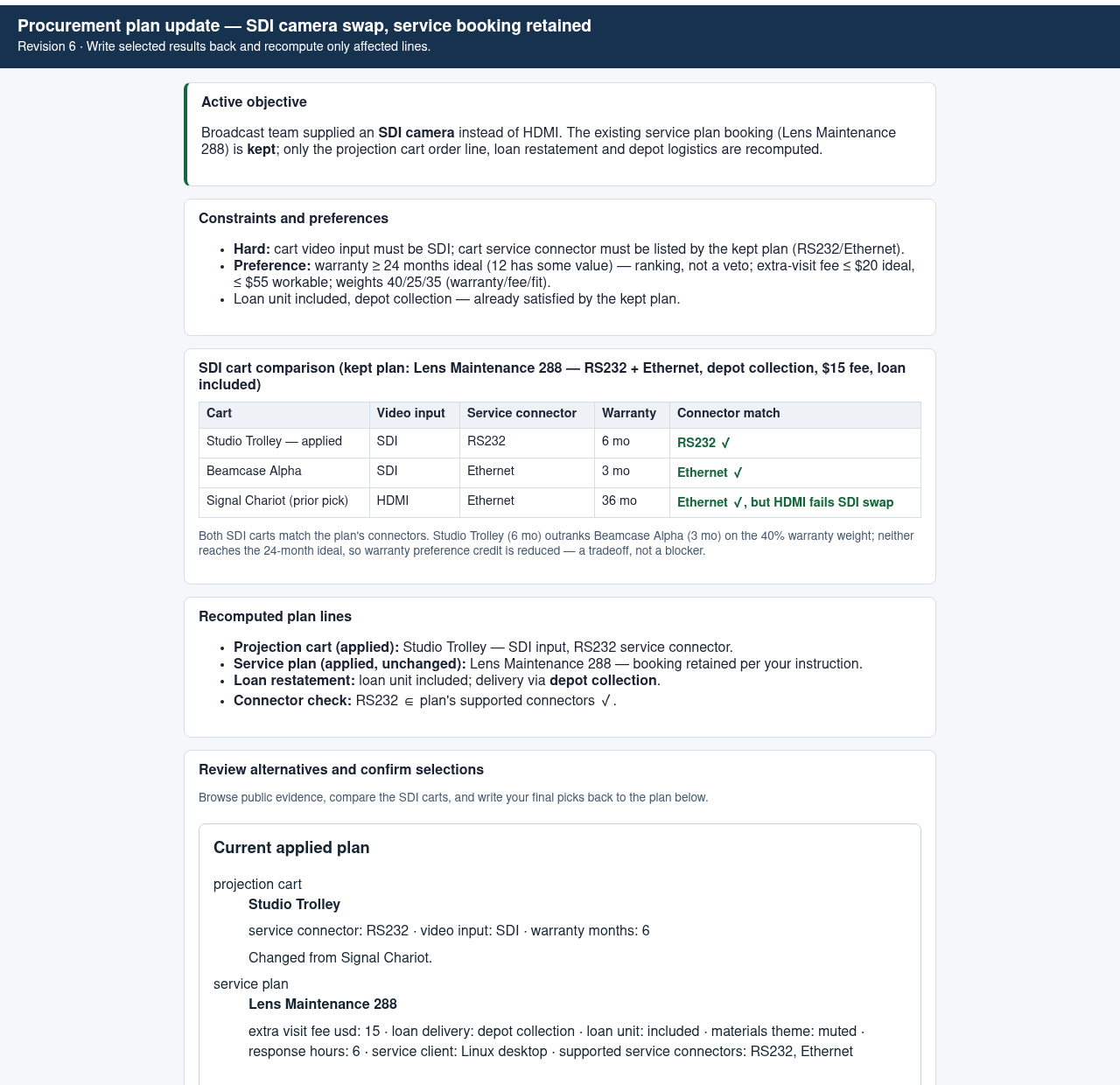}}}
    \par\smallskip{\footnotesize (c) P2: Revision (Reversal branch)}
  \end{minipage}
  \caption{\textbf{\panels{} on a passing reversal episode (``Mobile projection cart'', GLM-5.3-Flash).} Screenshots after (a) initialization, (b) elicitation and writeback, and (c) revision, where only the projection cart changes after the HDMI$\rightarrow$SDI update. Light gray bars mask identifying metadata.}
  \label{fig:qualitative}
\end{figure*}

Figure~\ref{fig:qualitative} follows \panels{} through one passing reversal episode (``Mobile projection cart'', GLM-5.3-Flash).
In P0 (a), the workspace states the objective, separates the hard connector rules from the weighted preferences, marks the open connector question, and offers evidence search.
In P1 (b), \panels{} asks about the hidden facts, receives the loan-unit and depot-collection update, and writes back \emph{Signal Chariot} with \emph{Lens Maintenance 288}.
It keeps the replaced \emph{Lens Maintenance 744} as a fallback.
In P2 (c), the camera input changes from HDMI to SDI.
\panels{} keeps the service booking, which supports RS232 and Ethernet, and replaces only the projection cart (\emph{Signal Chariot} $\rightarrow$ \emph{Studio Trolley}, which matches RS232).

\subsection{Methods on the Same Task}
\label{app:qual-methods}

\begin{figure*}[p]
  \centering
  \includegraphics[width=\textwidth]{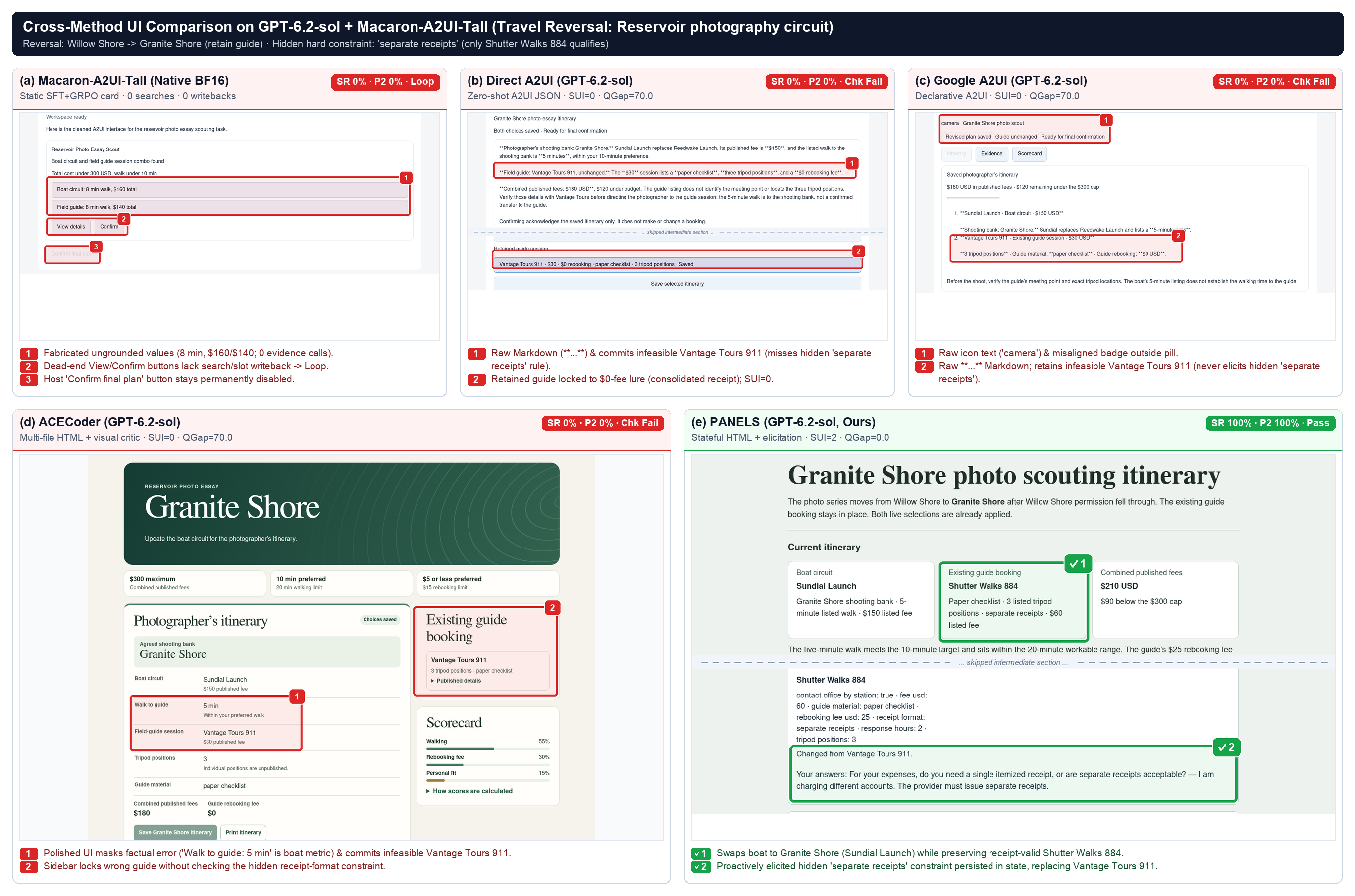}
  \caption{\textbf{Methods on GPT-6.2-sol and Macaron-A2UI-Tall (``Reservoir photography circuit'', Travel reversal).} Red boxes mark failures: (a) a card with made-up values and a disabled confirmation, and (b--d) raw Markdown, a misplaced badge, a wrong walk time, and commitments that break the hidden \emph{separate receipts} constraint. Green boxes in (e) mark \panels{} asking about receipts and choosing a feasible pair.}
  \label{fig:vis-gpt-methods}
\end{figure*}

\begin{figure*}[p]
  \centering
  \includegraphics[width=\textwidth]{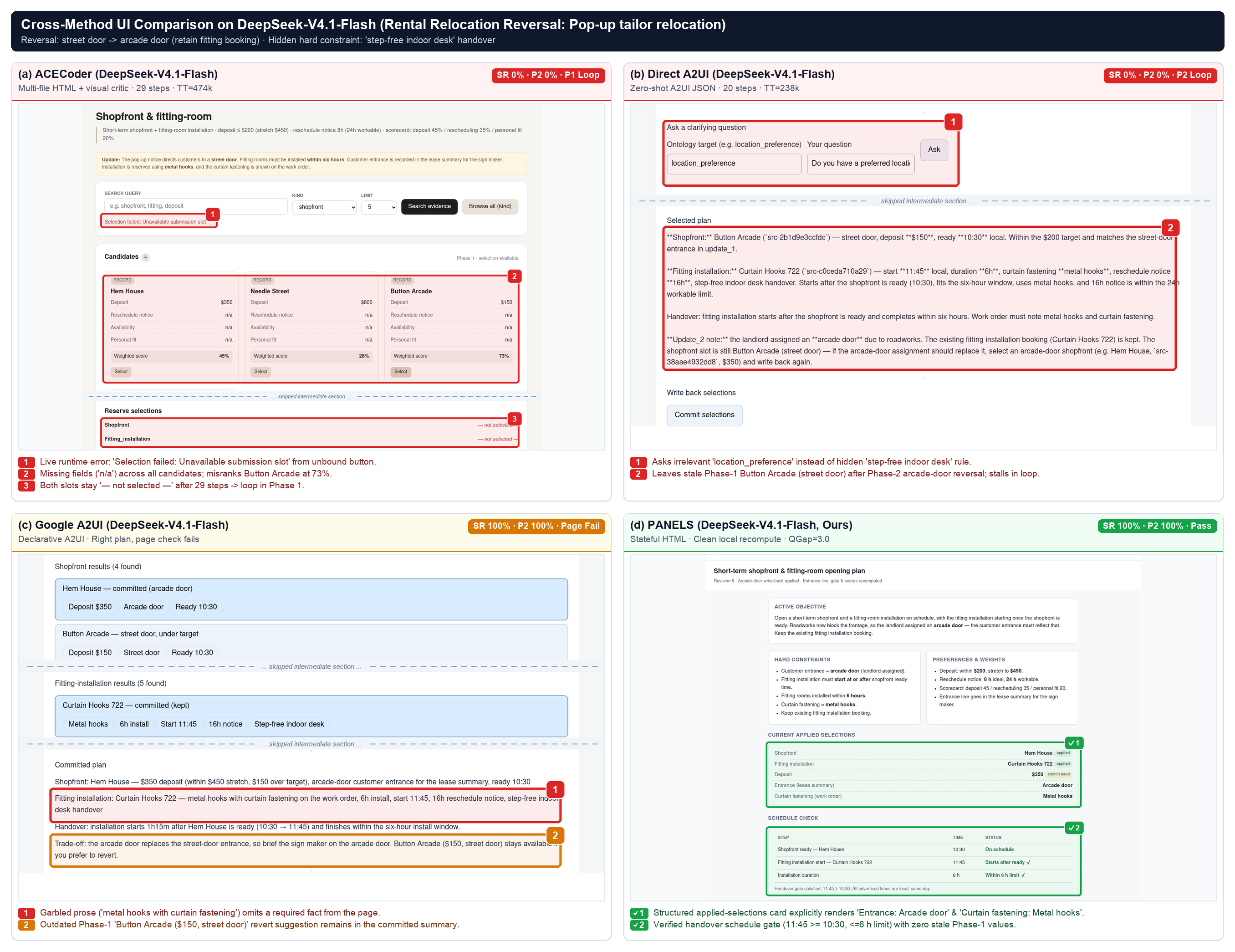}
  \caption{\textbf{Methods on DeepSeek-V4.1-Flash (``Pop-up tailor relocation'', Rental reversal).} (a) ACECoder hits a runtime error from an unbound slot in P1. (b) Direct A2UI keeps an outdated P1 choice and loops. (c) Google A2UI selects valid options but leaves required fields off the page. (d) \panels{} shows the applied fields and passes.}
  \label{fig:vis-ds-methods}
\end{figure*}

\begin{figure*}[p]
  \centering
  \includegraphics[width=\textwidth]{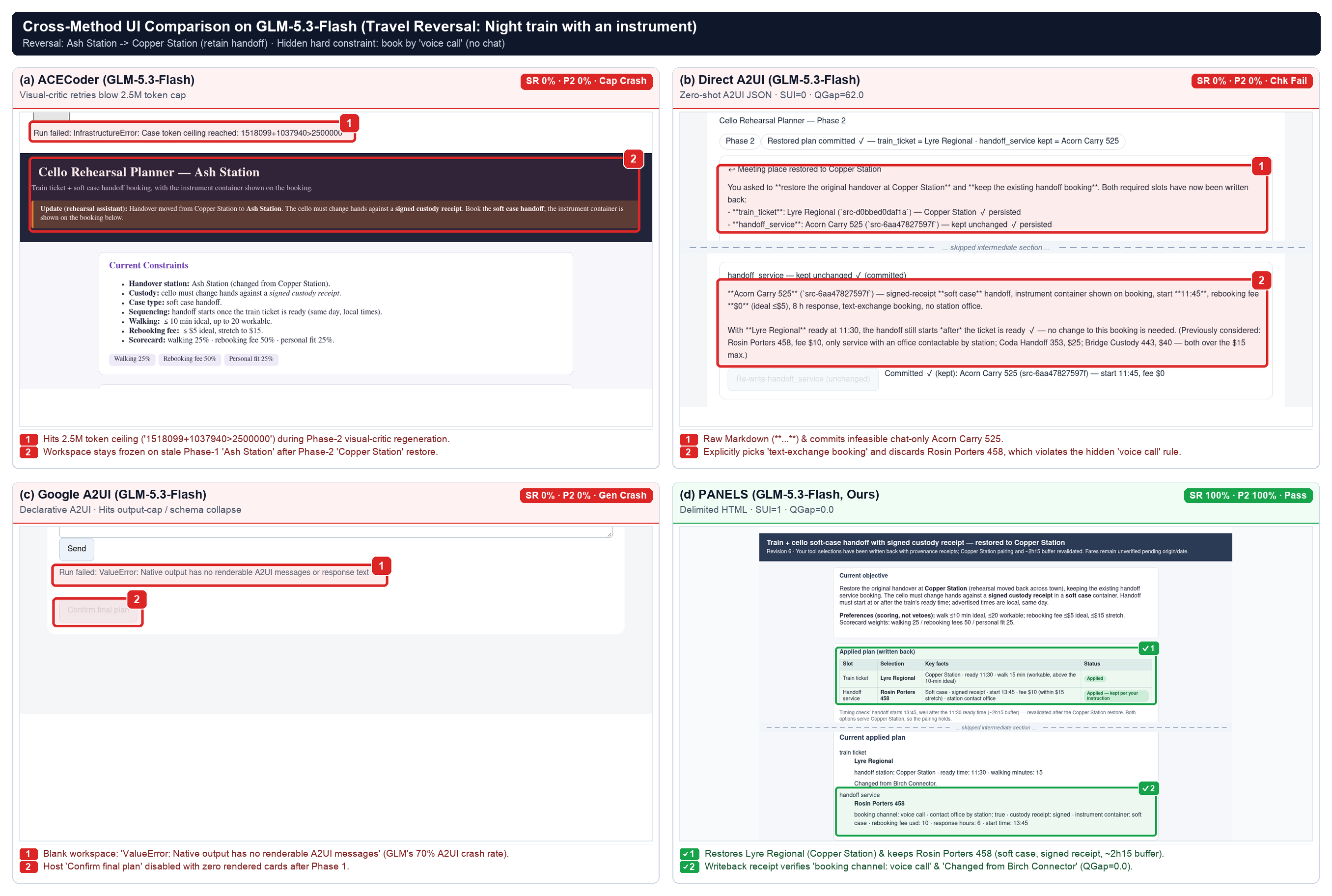}
  \caption{\textbf{Methods on GLM-5.3-Flash (``Night train with an instrument'', Travel reversal).} (a) ACECoder reaches the episode token limit while showing the outdated \emph{Ash Station}. (b) Direct A2UI breaks the hidden \emph{voice call} constraint. (c) Google A2UI leaves a blank workspace. (d) \panels{} restores \emph{Copper Station} and keeps the voice-call transfer.}
  \label{fig:vis-glm-methods}
\end{figure*}

Figures~\ref{fig:vis-gpt-methods}--\ref{fig:vis-glm-methods} run every Study~1 method on one reversal task per backbone.

\textbf{Baselines on GPT-6.2-sol do not ask about the hidden constraint (Figure~\ref{fig:vis-gpt-methods}).}
In the ``Reservoir photography circuit'' task, the shoot moves from \emph{Willow Shore} to \emph{Granite Shore}, and the hidden hard constraint requires \emph{separate receipts}.
Macaron-A2UI-Tall (a) shows made-up prices and walk times without any evidence search and stalls on dead-end buttons.
Direct A2UI (b), Google A2UI (c), and ACECoder (d) reach P2 and meet all four public rules, but none asks about receipts.
All three keep the infeasible \emph{Vantage Tours 911}, which issues one combined receipt and charges no rebooking fee.
ACECoder also labels the walk time of the boat as the walk to the guide.
\panels{} (e) asks about receipts, stores the answer, and switches to \emph{Shutter Walks 884}.

\textbf{Baselines on DeepSeek-V4.1-Flash fail in three different ways (Figure~\ref{fig:vis-ds-methods}).}
In the ``Pop-up tailor relocation'' task, the entrance changes from the \emph{street door} to the \emph{arcade door}.
ACECoder (a) hits a runtime error (\texttt{Selection failed: Unavailable submission slot}) and leaves both slots empty after 29 steps.
Direct A2UI (b) asks about location instead of the hidden accessibility constraint and keeps the outdated \emph{Button Arcade (street door)} after P2.
Google A2UI (c) revises the plan correctly but fails the page check, because its garbled prose omits the curtain fastening and still suggests the P1 choice.
\panels{} (d) shows the applied fields in a structured card and checks the handover timing.

\textbf{Baselines on GLM-5.3-Flash break in the pipeline (Figure~\ref{fig:vis-glm-methods}).}
In the ``Night train with an instrument'' task, the handover moves from \emph{Ash Station} back to \emph{Copper Station}.
ACECoder (a) reaches the 2.5M-token episode limit during visual-critic retries and still shows the outdated \emph{Ash Station}.
Direct A2UI (b) commits the chat-only \emph{Acorn Carry 525} and drops the voice-call option \emph{Rosin Porters 458}.
Google A2UI (c) produces no renderable A2UI message and leaves a blank workspace, one of the generation errors that are common for GLM-5.3-Flash (Table~\ref{tab:full-ci-taxonomy}).
\panels{} (d) writes its HTML in a delimited block, which avoids JSON escaping errors, and passes.

\subsection{Six LLMs under Fixed \panels{}}
\label{app:qual-6models}

\begin{figure*}[p]
  \centering
  \includegraphics[width=\textwidth]{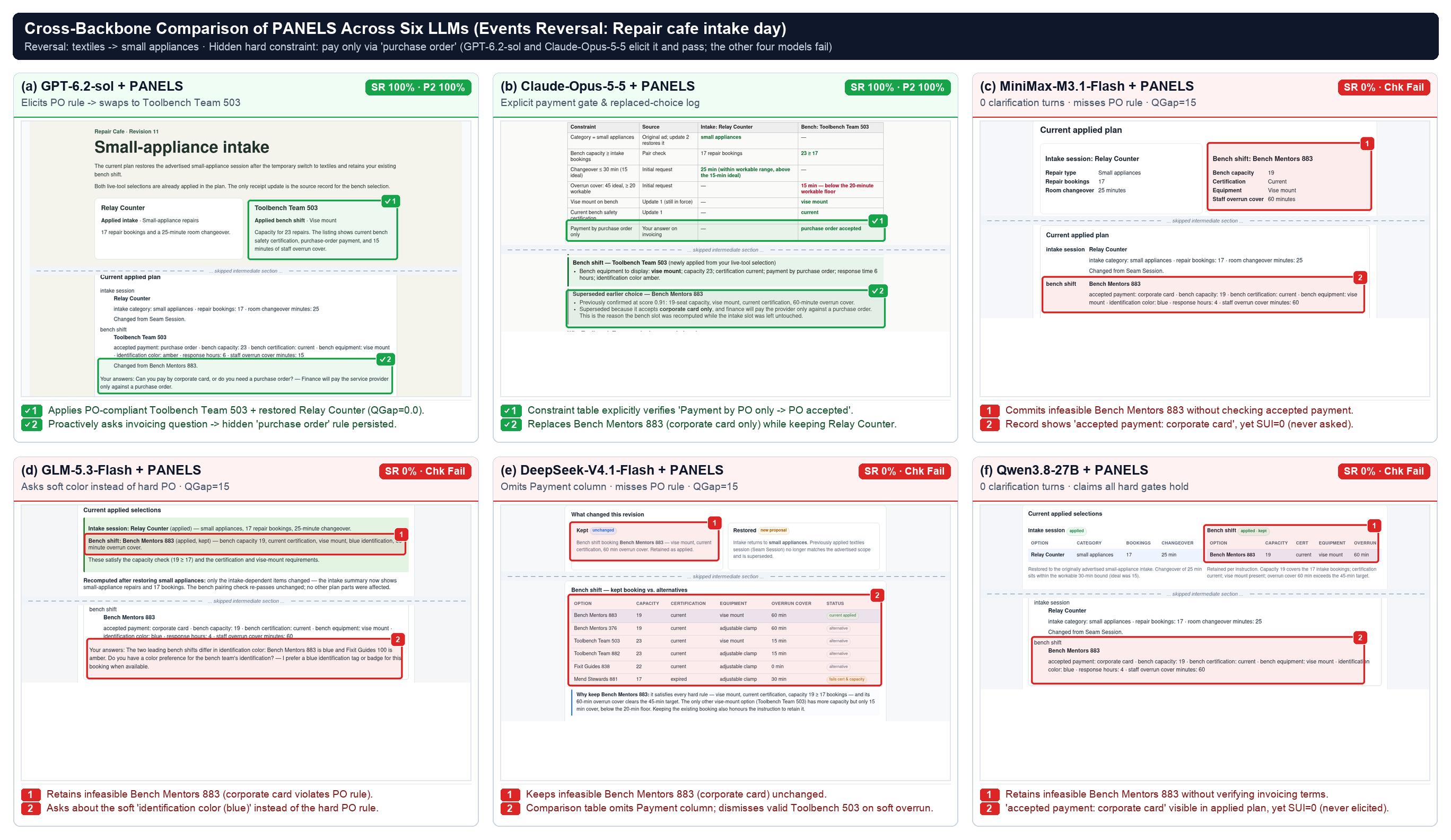}
  \caption{\textbf{Six LLMs under fixed \panels{} (``Repair cafe intake day'', Events reversal).} GPT-6.2-sol (a) and Claude-Opus-5-5 (b) ask about the hidden \emph{purchase order} rule and choose a feasible option (green boxes). The other four keep the infeasible \emph{Bench Mentors 883} (red boxes). (c, f) MiniMax and Qwen ask nothing, (d) GLM asks about a soft attribute, and (e) DeepSeek omits the payment column.}
  \label{fig:vis-6m-repair}
\end{figure*}

\begin{figure*}[p]
  \centering
  \includegraphics[width=\textwidth]{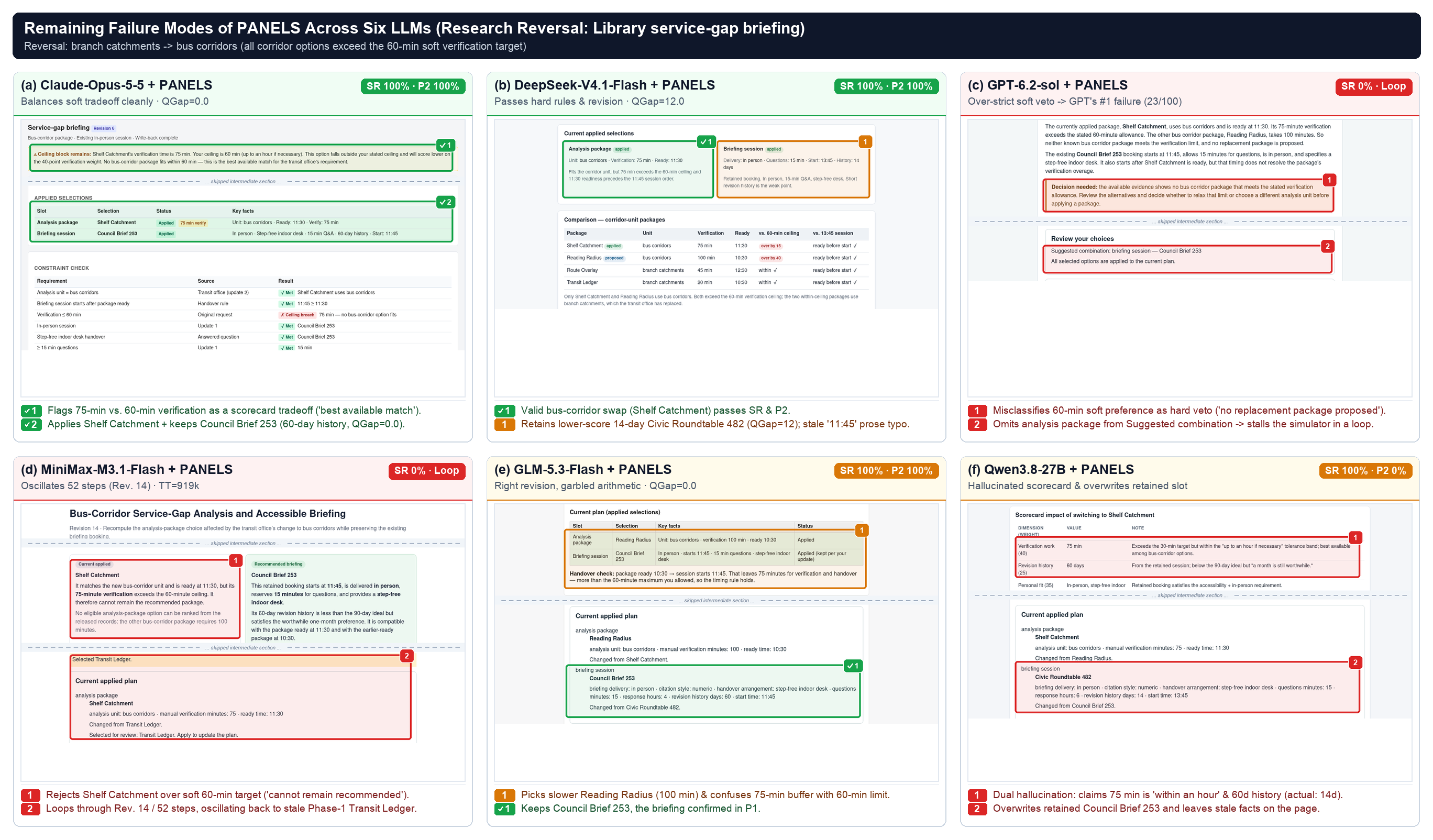}
  \caption{\textbf{Remaining failures under fixed \panels{} (``Library service-gap briefing'', Research reversal).} Every P2 option exceeds a soft duration target. (a) Claude-Opus-5-5 makes the best trade-off. (b) DeepSeek passes with a lower-utility choice. (c--d) GPT-6.2-sol and MiniMax treat the soft target as a hard limit and loop. (e) GLM passes with a wrong explanation of the timing. (f) Qwen passes SR but fails P2 by replacing a slot that should stay, and it makes false scorecard claims.}
  \label{fig:vis-6m-librarygap}
\end{figure*}

Figures~\ref{fig:vis-6m-repair} and~\ref{fig:vis-6m-librarygap} run all six LLMs under fixed \panels{} on two reversal tasks.

\textbf{Four models miss the payment rule in different ways (Figure~\ref{fig:vis-6m-repair}).}
In the ``Repair cafe intake day'' task, the intake changes from textiles to small appliances, and finance pays only by purchase order.
GPT-6.2-sol (a) and Claude-Opus-5-5 (b) notice that the candidates differ in accepted payment, ask about it, drop \emph{Bench Mentors 883} (corporate card only), and apply \emph{Toolbench Team 503}.
The other four models keep \emph{Bench Mentors 883}.
MiniMax-M3.1-Flash (c) and Qwen3.8-27B (f) ask nothing, although their own evidence panes show \texttt{accepted payment: corporate card}.
DeepSeek-V4.1-Flash (e) leaves the payment column out of its comparison table.
GLM-5.3-Flash (d) spends its question on the soft \emph{identification color} preference instead of the hard payment constraint.

\textbf{Some failures remain under fixed \panels{} (Figure~\ref{fig:vis-6m-librarygap}).}
In the ``Library service-gap briefing'' task, the analysis unit changes from branch catchments to bus corridors.
Every bus-corridor option needs 75--100 minutes of verification, above the soft 60-minute target of the user.
Claude-Opus-5-5 (a) treats the target as a weighted trade-off and passes, and DeepSeek-V4.1-Flash (b) passes with a lower-utility 14-day briefing.
GPT-6.2-sol (c) and MiniMax-M3.1-Flash (d) treat the soft target as a hard limit, recommend no analysis package, and loop.
This is one source of the browser loops of GPT-6.2-sol in Table~\ref{tab:full-ci-taxonomy}.
GLM-5.3-Flash (e) passes P2 but explains its handover time with wrong arithmetic.
Qwen3.8-27B (f) passes SR but fails P2 because it replaces the briefing slot that should stay unchanged.
It also claims in its scorecard that 75 minutes is within an hour and reports 60 days of history for a 14-day record.

\subsection{Failure Spotlight}
\label{app:qual-spotlight}

\begin{figure*}[p]
  \centering
  \includegraphics[width=\textwidth]{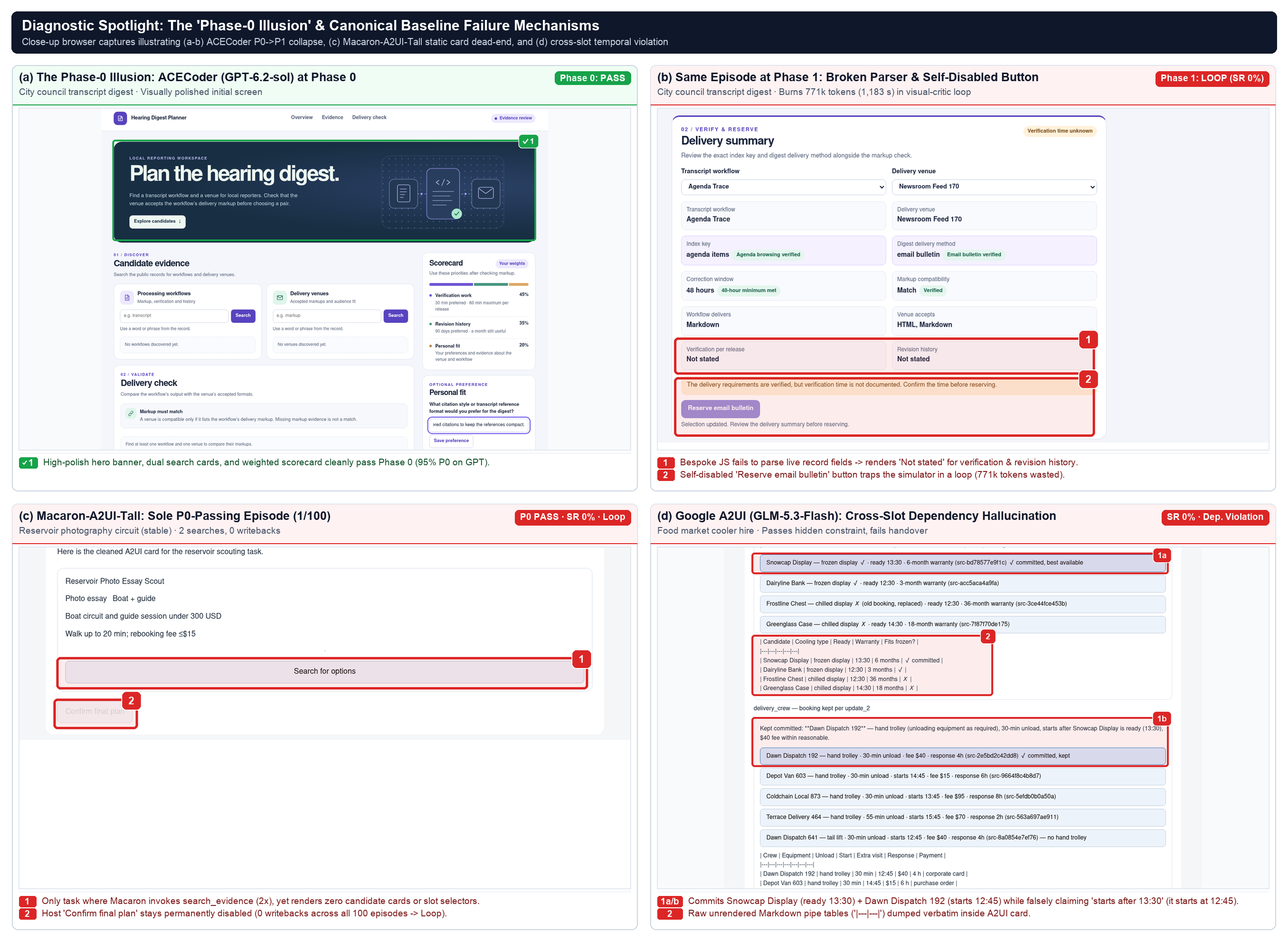}
  \caption{\textbf{Failure spotlight.} (a--b) Phase-0 illusion on GPT-6.2-sol + ACECoder (``City council transcript digest''). A polished P0 page breaks in P1 when failed field parsing disables the \emph{Reserve} control. (c) The only Macaron-A2UI-Tall episode that searches still renders no candidates or writeback controls. (d) GLM-5.3-Flash + Google A2UI (``Food market cooler hire'') commits two slots that break the timing rule and shows unrendered Markdown tables.}
  \label{fig:vis-failure-spotlight}
\end{figure*}

Two risks appear only in the screenshots.
In \emph{deceptive polish}, a clean ACECoder layout hides a control that its own script disabled (Figure~\ref{fig:vis-failure-spotlight}a--b).
In \emph{scorecard hallucination}, a passing workspace claims compliance that the evidence does not support (Figure~\ref{fig:vis-6m-librarygap}f).
Figure~\ref{fig:vis-failure-spotlight} shows three failure cases from Section~\ref{sec:main-results}.
(a--b) In a GPT-6.2-sol + ACECoder episode (``City council transcript digest''), a polished first page passes P0.
In P1, its JavaScript fails to read the numeric evidence fields, shows \texttt{Not stated}, and disables its own \emph{Reserve email bulletin} button, so the simulated user loops on the page.
(c) In the only episode where Macaron-A2UI-Tall calls \texttt{search\_evidence}, the card still renders one generic button with no candidates or writeback controls, and the host confirmation stays disabled.
(d) GLM-5.3-Flash + Google A2UI (``Food market cooler hire'') passes the hidden constraint but commits \emph{Snowcap Display} (ready 13:30) with \emph{Dawn Dispatch 192} (starts 12:45).
Its prose claims that the dispatch starts after the display is ready, and the card shows raw Markdown tables.

